\documentclass[letterpaper]{article} 
\usepackage{aaai2027}  
\usepackage[hyphens]{url}  
\usepackage{graphicx} 
\usepackage{natbib}  
\usepackage{caption} 
\usepackage{algorithm}
\usepackage{algpseudocode}

\usepackage{amsmath}
\usepackage{amssymb}
\usepackage{amsthm}
\usepackage{booktabs}
\usepackage{multirow}

\newtheorem{theorem}{Theorem}

\title{ROI-First Progressive Packetization and Transmission for Learned Image Codecs over Erasure Channels}

\author{
    Haodong Duan,
    Jian Chen\thanks{Corresponding author.},
    Jie Jia
}
\affiliations{
    College of Computer Science and Engineering, Northeastern University, Shenyang, China\\
    duanhd@mails.neu.edu.cn, jianchen@mail.neu.edu.cn, jiejia@mail.neu.edu.cn
}

\begin{document}

\maketitle

\begin{abstract}
Bitstreams produced by learned image codecs are fragile when transmitted over lossy narrowband communication links, as packet losses may disrupt the autoregressive entropy decoding process. To address this challenge, we propose a method named Packet-Aligned Semantic Grouping (PASG). This method facilitates the transmission of region-of-interest-first (ROI-first) packet-progressive streams using a frozen image codec, without the need for retraining. We first organize the latent symbols of the frozen codec into independently entropy-coded packet groups according to their saliency. To make this saliency-driven delivery compatible with the codec's autoregressive dependencies, we propose a deterministic replay mechanism that keeps the entropy-coding process synchronized between the encoding and decoding sides. We prove that this mechanism enables bit-exact recovery of all symbols in every completely received prefix that satisfies the replay conditions. Over packet-erasure channels, we further invoke unequal error protection to prioritize critical groups, enabling salient image regions to be recovered first and the complete image to be progressively restored as more groups are received. We validate the proposed PASG on a real LoRa communication system, where ROI-first delivery yields 2.7\,dB higher high-saliency-region PSNR (hi-ROI PSNR) than uniform delivery at half of the transmission airtime under matched protection. In simulations on three datasets, PASG improves hi-ROI BD-PSNR by 6.1--7.1\,dB over uniform delivery on the same frozen codec, and under matched-airtime packet erasures it also outperforms the trained progressive codecs DPICT and CTC by 2.4--5.1\,dB.
\end{abstract}

\begin{links}
    \link{Code}{https://github.com/aalance/PASG}
\end{links}

\section{Introduction}

Wireless image delivery facilitates visual monitoring and machine perception in remote environments with limited infrastructure. However, the existing communication systems can be narrowband and unreliable. For instance, systems like Long Range (LoRa) transmit only a few hundred bytes per second, and each packet is received with a certain probability \cite{semtechSX1276}. Therefore, it is crucial for useful content to reach the receiver before the link quality diminishes or the airtime budget is depleted. Both the order of delivery and the content being transmitted are important because the effectiveness of a monitoring or machine-perception system depends on the specific object of interest and its surrounding area, rather than on the overall quality of the entire image. An effective delivery scheme should prioritize important content, ensure that partially received data remains decodable, and be resilient against data losses.

\begin{figure}[t]
\centering
\includegraphics[width=\linewidth]{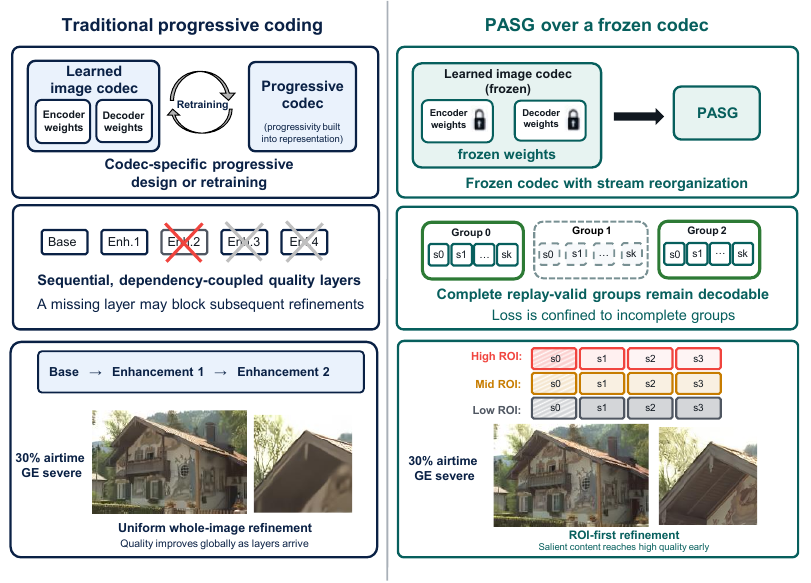}
\caption{Conventional progressive coding versus PASG.}
\label{fig:teaser}
\end{figure}

Modern learned image compression (LIC) achieves impressive rate-distortion performance by combining hyperpriors with autoregressive entropy models \cite{balle2018iclr-variational,liu2023tcm}. However, the features that make the bitstream compact also introduce risks during partial delivery. If a context symbol is missing, it alters the entropy parameters of every subsequent symbol that relies on it. As a result, the range decoder loses synchronization, rendering all later received data unusable. This makes conventional LIC bitstream delivery effectively all-or-nothing.

Progressive coding reduces the dependence on complete bitstream reception by enabling reconstruction from a partial bitstream. However, existing scalable codecs such as DPICT \cite{lee2022dpict} and CTC \cite{jeon2023ctc} progressively improve global image quality rather than prioritize regions of interest, as illustrated in Fig.~\ref{fig:teaser}. Moreover, their decoders require the encoded stream to be contiguous. Hence, an interior erasure still truncates the usable stream \cite{sha2025lossresilient}. ROI-aware and channel-robust methods provide content prioritization or loss resilience, but typically require retraining or codec redesign for a specific ROI definition, downstream task, or channel model \cite{kao2023transformer}. Therefore, existing methods cannot directly convert a deployed LIC codec into an ROI-first, packet-progressive stream that remains useful under packet erasures.

To address these problems, we propose Packet-Aligned Semantic Grouping (PASG), a retraining-free method that enables ROI-first packet-progressive transmission. PASG partitions entropy-dependent latent symbols into packet groups, each entropy-coded as an independently framed packet stream. For each group, deterministic replay completes unavailable latent positions with quantized conditional means, enabling the encoder and receiver to construct identical entropy contexts. PASG then transmits dependency-critical groups first and orders the remaining groups by spatial saliency. Under packet erasures, matched-airtime retransmission further protects the groups required for subsequent decoding. The main contributions of this paper are summarized as follows:

\begin{itemize}
    \item We propose PASG, a retraining-free framework that converts a frozen LIC codec into an ROI-first, packet-progressive stream by organizing latent symbols into independently entropy-coded groups ordered by spatial saliency.

    \item We develop a deterministic replay mechanism based on quantized conditional means and prove that it guarantees bit-exact decoding of every completely received valid prefix.

    \item We validate PASG on three datasets, multiple codec backbones with causal entropy dependencies, and simulated and real LoRa erasure channels, demonstrating consistent ROI gains under partial reception.
\end{itemize}

\section{Related Work}

\paragraph{Learned and progressive compression.}
Modern LIC utilizes end-to-end training to derive optimal latent representations. Hyperpriors model latent distributions \cite{balle2018iclr-variational}, while autoregressive context models capture dependencies among latent symbols \cite{minnen2018jointpriors}. Subsequent work improves coding efficiency and decoding complexity through attention \cite{cheng2020anchor}, channel-wise slicing \cite{minnen2020channelwise}, grouped context mixing \cite{li2024groupedmixer}, and Transformer--CNN hybrids such as TCM \cite{liu2023tcm}. Progressive LIC further enables coarse-to-fine reconstruction through trit-plane coding \cite{lee2022dpict,jeon2023ctc}, variance-aware masking \cite{vam2025progressive}, or double-tail-drop training \cite{hojjat2023progdtd}. These methods rely on specialized codec designs or training strategies. Unlike sequential channel-wise progressive decoding or latent completion alone, PASG uses deterministic replay to enable ROI-first spatial reordering on a frozen codec while preserving bit-exact entropy decoding.

\paragraph{ROI coding and semantic communications.}
ROI-aware codecs allocate more bits to important regions under limited bandwidth. Existing approaches use implicit neural representations \cite{moric2025}, learned bit allocation \cite{roi2025implicit}, region-adaptive generative modeling \cite{region2026genadaptive}, or task-oriented feature prioritization \cite{picm2025machine}. However, these capabilities are generally built into the codec architecture or training objective, making them difficult to apply to frozen codecs. Deep joint source-channel coding jointly learns source representation and channel transmission \cite{bourtsoulatze2019deepjscc,xie2021semantic}, with extensions for bandwidth adaptation \cite{yang2023witt} and content-aware IoT offloading \cite{limitnet2024}. Such methods typically require channel-aware training and do not transform an existing LIC codec into an independently decodable, ROI-first packet stream.

\paragraph{Error-resilient packet transmission.}
Classical methods improve robustness through redundancy and packet scheduling. Unequal loss protection assigns different redundancy levels to coding layers \cite{mohr2000ulp}, while LT and Raptor codes recover data from sufficiently many received symbols \cite{luby2002lt,shokrollahi2006raptor}. Rate-distortion optimized streaming schedules packets by their expected quality contribution under loss \cite{chou2006rdo,yousefizadeh2004distortion}. However, these methods operate on formed bitstreams and do not resolve the entropy dependencies of autoregressive LIC. Recent approaches incorporate loss resilience into codec training through spatial--channel rearrangement \cite{sha2025lossresilient} or masked-token prediction \cite{wang2025resicomp}. They require specialized training rather than restructuring a frozen codec into independently framed packets for progressive decoding and retransmission.

\section{Method}
\label{sec:method}

\begin{figure*}[t]
\centering
\includegraphics[width=0.90\linewidth]{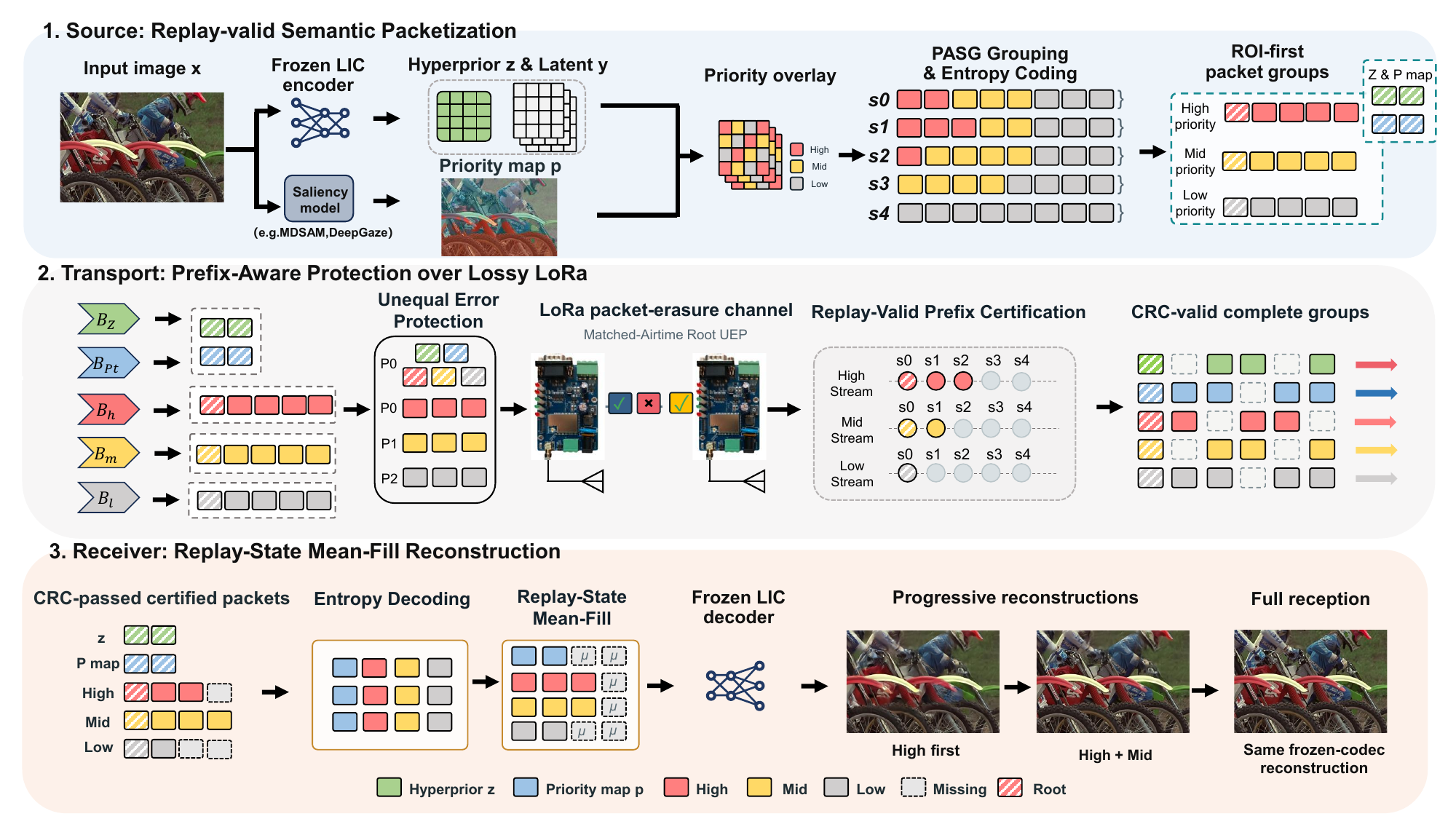}
\caption{Overview of PASG for ROI-first progressive transmission over packet-erasure channels.}
\label{fig:overview}
\end{figure*}

Fig.~\ref{fig:overview} illustrates how PASG operates on a frozen LIC codec. The encoder first produces a hyperprior and a sequence of latent slices. PASG organizes these latent symbols into separately coded packet streams and determines their transmission order from the codec dependencies and the spatial saliency map. The resulting schedule establishes the decoding context before progressively delivering content from high- to low-saliency regions.

For each scheduled stream, both endpoints reconstruct the same entropy-coding context using the symbols already shared between them and common predictions for the remaining symbols. This process, termed replay, enables the receiver to decode each completely received stream and update its latent representation. At any intermediate stage, the receiver fills the undelivered content with the same predictions and passes the completed representation to the frozen synthesis decoder.

\subsection{Replay-Valid Entropy Packetization}
\label{sec:grouping}
A frozen LIC codec produces side information $\hat z$ and quantized main latents $\hat y=(\hat y_u)_{u\in V}$. Its entropy model follows an acyclic context graph $\mathcal G=(V,E)$ and is factorized as
\begin{equation}
p(\hat y\mid\hat z)=\prod_{u\in V}p_u(\hat y_u;\theta_u),
\qquad
\theta_u=f_u(\hat z,r_{\mathrm{Pa}(u)}),
\end{equation}
where $\mathrm{Pa}(u)$ denotes the parents of symbol $u$, and $r_{\mathrm{Pa}(u)}$ is their context available to the entropy coder. Because the distribution of each symbol depends on this context, directly reordering spatial regions can cause the encoder and receiver to use different entropy distributions.

In practice, the entropy coder uses the finite-precision integer table, which is given by
\begin{equation}
T_u(r)=Q_{\rho}\!\left(P_u(\cdot\mid\hat z,r_{\mathrm{Pa}(u)})\right),
\label{eq:integer-table}
\end{equation}
where $P_u$ is the full discrete distribution predicted for symbol $u$, and $Q_\rho$ converts it into an integer CDF under a fixed numerical protocol. Exact decoding requires both endpoints to generate the same tables in the same symbol order~\cite{rissanen1979arithmetic,said2004arithmetic}. PASG maintains this agreement through deterministic replay.

Let $\Pi=(F_0,\ldots,F_K)$ denote the ordered group schedule, where $F_k\subseteq V$ is the symbol set encoded in group $k$. We define $A_{-1}=\varnothing$ and $A_k=\bigcup_{j=0}^{k}F_j$, so that $A_{k-1}$ contains all symbols committed before processing group $F_k$. From any committed set $A$, PASG constructs the replay tensor recursively in a topological order of $\mathcal G$ as
\begin{equation}
[\mathcal R_A(\hat y,\hat z)]_u=
\begin{cases}
\hat y_u, & u\in A,\\
\mu_u\!\left(\hat z,[\mathcal R_A]_{\mathrm{Pa}(u)}\right), & u\notin A,
\end{cases}
\label{eq:replay}
\end{equation}
where $\mu_u$ is the deterministically quantized conditional mean predicted for an uncommitted symbol from its replayed parent context.

Thus, the replay tensor preserves committed symbols while assigning the same predicted values to all remaining symbols at both endpoints. It provides both a shared context for entropy coding and a complete latent tensor for intermediate reconstruction.

Before encoding group $F_k$, the encoder constructs the pre-group replay tensor $\mathcal R_{A_{k-1}}$ without using any true symbol outside $A_{k-1}$. It then generates the table $T_u\big([\mathcal R_{A_{k-1}}]_{\mathrm{Pa}(u)}\big)$ for each $u\in F_k$ and encodes the group as an independent stream. The receiver reconstructs the same pre-group replay tensor and tables before decoding the stream. Once $F_k$ is completely received and decoded, its recovered symbols are committed to form $A_k$.

\paragraph{Replay-valid prefix.}
A schedule prefix $A_k$ is \emph{replay-valid} if the following conditions hold:
(i) the side information, schedule, and group descriptors have been received and passed their integrity checks;
(ii) every group $F_0,\ldots,F_k$ is complete, CRC-valid, and independently framed, and the receiver accepts no group beyond the first incomplete group;
(iii) both endpoints follow the same completion rule, CDF quantization, numerical protocol, replay order, and symbol order; and
(iv) for each group $F_j$, the encoder derives its entropy parameters only from $\hat z$ and the pre-group replay tensor $\mathcal R_{A_{j-1}}$, without accessing any true symbol outside $A_{j-1}$.
Conditions (i) and (ii) are verifiable from the received stream, whereas conditions (iii) and (iv) are fixed by the codec protocol. Replay validity requires common protocol rules and admissible inputs, but does not assume that the endpoints have already constructed identical replay tensors or entropy tables.

\begin{theorem}[Replay synchronization]
\label{thm:replay-sync}
For every replay-valid prefix $A_k$, the receiver recovers all symbols in $A_k$ exactly. Before processing each group $F_j$, the encoder and receiver construct the same replay tensor and therefore the same ordered sequence of tables $T_u$.
\end{theorem}

\begin{proof}
We induct on $j$ over the claim that, before processing $F_j$, both endpoints hold the same committed set $A_{j-1}$ and the same values on it. For $j=0$, the claim holds because $A_{-1}=\varnothing$ at both endpoints. Assume that it holds for some $0\le j\le k$. Together with condition~(i), the induction hypothesis gives both endpoints the same inputs to \eqref{eq:replay}. By condition~(iii), they evaluate the same deterministic recursion and obtain the same pre-group replay tensor, while condition~(iv) ensures that this is the tensor used by the encoder to code $F_j$. Equation~\eqref{eq:integer-table} therefore yields the same ordered table sequence for $F_j$. By condition~(ii), $F_j$ is complete and independently framed (each group is entropy-coded as its own rANS stream), so under the common table sequence, symbol order, and coder protocol, the rANS decoder recovers exactly the symbols written by the encoder. The endpoints consequently agree on $A_j$ and its values, establishing the claim for $j+1$. Induction proves exact recovery of every group $F_0,\ldots,F_k$ and hence of every symbol in $A_k$.
\end{proof}

Once the pre-group replay tensor is fixed, symbols that do not depend on one another can be partitioned into independently framed groups under the same shared state. For the TCM backbone, which divides the main latent into $S{=}5$ channel-autoregressive slices, PASG further partitions the spatial symbols of each slice into three saliency regions, yielding $3S{=}15$ independently framed data groups alongside the header, priority, and hyperprior streams. Each group is entropy-coded as one rANS stream and then segmented into LoRa frames.

\subsection{ROI-First Semantic Scheduling}
\label{sec:graded}

\paragraph{Priority map.}
For each image, MDSAM \cite{gao2024mdsam} produces a saliency map $M_x\in[0,1]^{H\times W}$. The analysis transform downsamples by $16{\times}$, so each latent cell corresponds to a $16{\times}16$ pixel block. PASG partitions the latent grid into non-overlapping tiles of side $\tau{=}4$ latent cells (a $16\tau{\times}16\tau{=}64{\times}64$ pixel patch) and scores each tile by its mean image-space saliency, which is given by
\begin{equation}
\label{eq:tilesaliency}
\bar{m}_t \;=\; \frac{1}{|\Omega_t|}\sum_{(i,j)\,\in\,\Omega_t} M_x(i,j),\quad t\in\mathcal{T},
\end{equation}
where $\Omega_t$ is the $(16\tau)^2$-pixel patch covered by tile $t$. Tiles are ranked by descending $\bar{m}_t$ and split $\tfrac{3}{16}:\tfrac{5}{16}:\tfrac{8}{16}$ into \emph{high} ($p{=}2$), \emph{mid} ($p{=}1$), and \emph{low} ($p{=}0$) regions. The roughly geometric ratio concentrates the early transmission budget on the smallest, most salient region. The discrete map is serialized into a $35$-byte priority stream for the receiver; because it controls only scheduling, an inaccurate ROI prediction reduces early gains without affecting decoding correctness.

\paragraph{Progressive scheduling units.}
The scheduling unit is a cell $(s,t)$: the symbols of channel slice $s$ inside tile $t$. Recall the schedule $\Pi=(F_0,\ldots,F_K)$ and its prefixes $A_k$ from above. PASG imposes the contiguous-slice design invariant
\begin{equation}
\label{eq:contig}
\{s:(s,t)\in A_k\}
= \{0,\dots,d_t(k){-}1\},\qquad \forall t,
\end{equation}
for some depth $d_t(k)\in\{0,\ldots,S\}$. This invariant gives each tile monotone refinement and commits its delivered within-tile predecessors. Cross-tile context positions receive their values from the shared replay tensor. Exact entropy decoding follows from Theorem~\ref{thm:replay-sync}, rather than an equivalence between slice contiguity and true-parent closure in the full entropy graph.

\paragraph{ROI-first order.}
After the control streams (header, priority stream, hyperprior), the schedule sends the high, mid, and low-saliency region streams in that order. Within a region, slices run from $0$ to $S{-}1$, and high-saliency tiles reach full depth before mid tiles start. After all regions reach full slice depth, the receiver obtains the complete latent representation.

\subsection{Mean-Filled Replay}
\label{sec:fill}
ROI-first scheduling may transmit a high-saliency group ahead of latent positions that would ordinarily contribute to its entropy context. PASG therefore uses the replay construction in~\eqref{eq:replay} to fill these uncommitted positions with deterministic quantized conditional means, allowing both endpoints to construct the same entropy context. Specifically, for any committed set $A\subseteq V$, the replay tensor is instantiated as
\begin{equation}
\label{eq:meanfill}
[\mathcal R_A]_u=
\begin{cases}
\hat y_u, & u\in A,\\
\mathcal Q_{\mu}\!\left(
\mathbb E\!\left[
\hat y_u
\mid
\hat z,[\mathcal R_A]_{\mathrm{Pa}(u)}
\right]\right), & u\notin A,
\end{cases}
\end{equation}
where $\mathcal Q_{\mu}$ fixes the datatype, precision, rounding rule, and tie-breaking behavior. Uncommitted positions are evaluated recursively in a fixed topological order, so both endpoints obtain the same replay tensor from the same committed prefix and condition~(iii) of replay-validity is satisfied.

The conditional mean is not an arbitrary choice among deterministic completion rules: writing $C=(\hat z,[\mathcal R_A]_{\mathrm{Pa}(u)})$ for the shared conditioning context, any deterministic value $a$ placed at an uncommitted position incurs $\mathbb E[(\hat y_u-a)^2\mid C]=\operatorname{Var}(\hat y_u\mid C)+(a-\mathbb E[\hat y_u\mid C])^2$, which is minimized at $a=\mathbb E[\hat y_u\mid C]$. PASG uses the quantized counterpart of this minimizer to preserve endpoint agreement; we verify its image-space benefit experimentally in the Experiments section.

At any certified prefix $A_k$, the receiver retains the recovered values on $A_k$, fills all remaining positions according to~\eqref{eq:meanfill}, and passes the completed tensor to the frozen synthesis decoder. As additional groups are committed, their decoded values replace the corresponding replay values, producing progressively refined reconstructions without modifying the codec.

\subsection{Prefix Protection under Erasures}
\label{sec:problem}

The receiver discards CRC-failed frames and identifies the largest replay-valid prefix whose control data and groups are complete. It entropy-decodes this prefix using the corresponding pre-group replay tensors, commits the recovered symbols, and completes all remaining latent positions according to~\eqref{eq:meanfill} before reconstruction.

Packet losses are not equally harmful. Losing a control or root packet blocks extension of the certified prefix, whereas losing a late refinement packet removes only the corresponding reconstruction detail. PASG therefore defines four priority classes. The prefix-critical class $P0c$ contains the header, priority stream, hyperprior $\hat z$, and the slice-0 root group of each saliency region. The remaining high-, mid-, and low-saliency groups with slice index $s>0$ form $P0s$, $P1$, and $P2$, respectively.

Under matched airtime, the good, medium, and bad protection profiles use total-send counts $(1,1,1,1)$, $(3,3,2,1)$, and $(4,4,2,1)$ for $(P0c,P0s,P1,P2)$, respectively. Each additional copy replaces a packet from the end of the ROI-first stream, reallocating airtime from late low-saliency refinements to higher-priority packets while preserving the original transmission order.

\section{Experiments}

\subsection{Setup}
\label{sec:setup}

\paragraph{Backbone and schedule.}
The main experiments run PASG on a frozen TCM codec \cite{liu2023tcm} ($\lambda{=}0.05$, $S{=}5$ slices). MDSAM saliency regions are computed once per image and shared across methods. Erasure experiments use $232$-byte LoRa frames, and a stream is decodable only when its framing and replay-validity requirements are met. Channel parameters and deterministic paired-trace construction are detailed in the Appendix (Table~\ref{tab:channel-params}). All comparisons are paired.

\paragraph{Delivery schedules and baselines.}
On the same frozen TCM codec, we compare PASG with \emph{TCM uniform}, which uses the identical $15$ encoded groups, packet payloads, encoding replay contexts, entropy tables, mean filling, and matched-airtime protection. The only difference is the send order: TCM uniform emits groups slice-major (all regions of slice~$0$, then slice~$1$, and so on), whereas PASG emits them region-major. Fixing contexts and payloads at identical granularity ($15$ points) isolates scheduling gains; we also verify against a true-context re-encoded uniform control below. \emph{Tier} retains PASG's high-, mid-, and low-saliency priorities while delivering each region as a single $S$-slice stage. External baselines include \emph{JPEG2000} and the trained progressive codecs \emph{ProgDTD} \cite{hojjat2023progdtd}, \emph{DPICT} \cite{lee2022dpict}, \emph{CTC} \cite{jeon2023ctc}, and \emph{VaM-PIC} \cite{vam2025progressive}. Because its quality-level streams are not nested, VaM-PIC is reported as an oracle upper bound under erasures.

\paragraph{Erasure channels and matched protection.}
We use independent frame erasures at PER $\in\{0.15,0.30\}$ and a bursty Gilbert--Elliott channel. Table~\ref{tab:erasure} reports PER~$0.15$ and the GE channel, while Appendix Table~\ref{tab:per030-erasure} reports PER~$0.30$. All methods share packet size, retry profile, trace, and absolute airtime budget. Retransmissions are funded by tail-dropping late packets, and external codecs apply UEP in their native progressive order. For image $i$ and channel $c$, $R_0(i,c)$ is the mean no-retry TCM session airtime (identical for PASG and TCM uniform: one send per packet plus per-window control) over $30$ frozen anchor traces, and every method is evaluated at $B{=}\alpha R_0(i,c)$.

\paragraph{Datasets and metrics.}
We evaluate on Kodak-24, DIV2K-valid (100 images), and CLIC2020-valid (102 images), reporting full-image and hi-ROI PSNR on shared MDSAM masks as well as MDSAM-independent DeepGaze IIE and COCO evaluations (Tables~\ref{tab:deepgaze}--\ref{tab:coco-fairness} and Appendix Table~\ref{tab:erasure-deepgaze}). For primary cross-codec erasure comparisons, every failed trial is assigned the same per-image flat-gray reconstruction, removing any advantage from a codec-specific fallback. We denote the fraction of trials yielding a valid reconstruction by Succ., the success-conditioned hi-ROI PSNR by $Q_{\rm succ}$, and the common-gray failure-aware hi-ROI PSNR by $Q_{\rm gray}$. The earliest-usability metric $T_{28}$ is the smallest tested budget fraction $\alpha$ for which $Q_{\rm gray}$ reaches $28$\,dB. PASG's stronger $\hat z$-only conditional-mean fallback is analyzed separately as a codec property and is not used to claim a cross-codec quality advantage.

\subsection{Clean-Channel Delivery}
\label{sec:rd}

\begin{figure}[!tb]
\centering
\includegraphics[width=0.86\columnwidth]{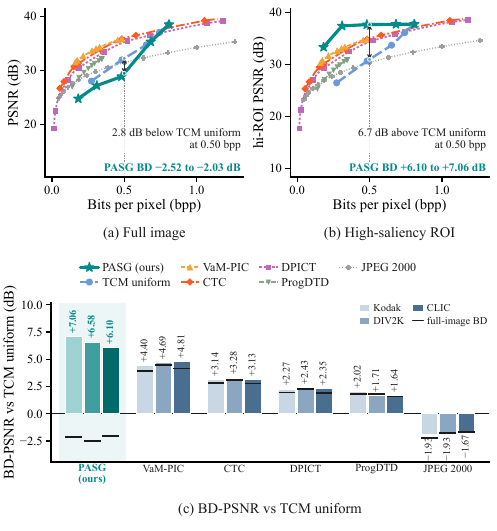}
\caption{Clean-channel delivery: (a,b) equal-weighted DIV2K/CLIC R--D curves; (c) BD-PSNR vs.\ TCM uniform (bars: hi-ROI; dashes: full image; callouts: paired gap at $0.50$\,bpp).}
\label{fig:cleanrd}
\end{figure}

We first establish the scheduling gain without channel loss, where budget truncation is the deterministic limit of partial reception. Fig.~\ref{fig:cleanrd} sets PASG against external progressive codecs, with curves macro-averaged over DIV2K and CLIC: the PASG curve reaches near-final hi-ROI quality within its earliest received fraction (b), and the same curves show the price, a global-fidelity dip from mean-filled backgrounds on the way to the shared TCM endpoint (a). In BD-PSNR against TCM uniform (c), PASG achieves the largest hi-ROI BD-PSNR gains across all three datasets (6.1--7.1\,dB), outperforming all trained progressive codecs. This ROI advantage comes at a 2.0--2.5\,dB cost in full-image BD-PSNR, while JPEG\,2000 underperforms TCM uniform. Even when slice-first uniform delivery is re-encoded with true autoregressive contexts ($0.43$--$0.54\%$ lower bitrate), PASG still improves hi-ROI BD-PSNR by $5.1$--$5.8$\,dB across the three datasets (Appendix Table~\ref{tab:reencoded-uniform}). Table~\ref{tab:overhead} summarizes PASG's coding, header, and runtime overhead (details in Appendix Tables~\ref{tab:full-reception} and~\ref{tab:packetization-overhead}). Table~\ref{tab:fill} further compares deterministic completion rules on Kodak-24, where conditional-mean filling outperforms zero, global-mean, and neighbor filling by $5.2$--$9.8$\,dB across all prefixes, while joint synthesis keeps region boundaries smoother than hard pixel stitching (seam ratio $1.22$ vs.\ $1.73$ at $25\%$ airtime, reaching $1.00$ at full reception; Appendix Table~\ref{tab:seam-ratio}). Sensitivity ablations confirm that our default $15$-group schedule and tile size $\tau{=}4$ offer the best trade-off; full ablations appear in Appendix Tables~\ref{tab:group-tau-ablation} and~\ref{tab:supp-scheduling}.

\begin{table}[!tb]
\centering
\small
\setlength{\tabcolsep}{2.5pt}
\begin{tabular}{@{}lll@{}}
\toprule
Overhead / metric ($\lambda{=}0.05$) & PASG & Native TCM \\
\midrule
Coding$^{\dagger}$ (incl.\ $35$\,B map) & $+0.88\%$ ($+0.0068$\,bpp) & $0$ \\
Full-rec.\ $\Delta$PSNR & $+0.0020$ (max $0.0139$)\,dB & $0$ \\
Frame headers ($10$\,B/pkt)$^{*}$ & $2{,}070$\,B ($4.5\%$ TX) & -- \\
Encode time (A100) & $0.30$\,s ($+0.04$\,s MDSAM) & $0.14$\,s \\
Full decode time (A100) & $0.32$\,s & $0.15$\,s \\
\bottomrule
\end{tabular}
\caption{Overhead and A100 runtime on Kodak-24 ($\lambda{=}0.05$). $^{\dagger}$Mean per-image excess ($334$\,B: $35$\,B map $+$ $299$\,B rANS/replay; hyperprior identical). $^{*}$One send of $207$ data frames ($45{,}975$\,B TX; pooled ratio); at LoRa $\lambda{=}0.0025$: $494$\,B ($49.4$ frames, $5.3\%$).}
\label{tab:overhead}
\end{table}

\begin{table}[!tb]
\centering
\small
\setlength{\tabcolsep}{3.5pt}
\begin{tabular}{@{}lrrr@{}}
\toprule
Completion rule & high $s_0$ & high & high$+$mid \\
\midrule
Zero fill & $13.75$ & $14.75$ & $17.14$ \\
Global mean & $16.53$ & $14.86$ & $17.62$ \\
Neighbor fill & $17.69$ & $15.87$ & $19.50$ \\
\textbf{Cond.\ mean (ours)} & $\mathbf{22.86}$ & $\mathbf{23.41}$ & $\mathbf{26.89}$ \\
\bottomrule
\end{tabular}
\caption{Deterministic completion full-image PSNR (dB) on Kodak-24 (full-latent oracle: $38.01$\,dB).}
\label{tab:fill}
\end{table}

\subsection{Erasure-Channel Comparison}
\label{sec:erasure}

\begin{table*}[!t]
\centering
\small
\setlength{\tabcolsep}{3.1pt}
\begin{tabular}{@{}llrrrrrrrr@{}}
\toprule
& & \multicolumn{4}{c}{PER 0.15} & \multicolumn{4}{c}{GE severe} \\
\cmidrule(lr){3-6}\cmidrule(lr){7-10}
Method & Protection & $T_{28}\!\downarrow$ & Succ.$\uparrow$ & $Q_{\rm succ}\!\uparrow$ & $Q_{\rm gray}\!\uparrow$ & $T_{28}\!\downarrow$ & Succ.$\uparrow$ & $Q_{\rm succ}\!\uparrow$ & $Q_{\rm gray}\!\uparrow$ \\
\midrule
Uniform (TCM) & medium & 1.3 & .902 & 23.94 & 22.84 & 1.3 & .911 & 23.95 & 22.95 \\
DPICT & medium & 1.0 & \textbf{.981} & 28.66 & 28.37 & $>$1.3 & \textbf{.983} & 27.78 & 27.52 \\
CTC & medium & 0.7 & .952 & 30.70 & 29.83 & 0.7 & .933 & 30.43 & 29.21 \\
VaM-PIC$^{\dagger}$ & medium & 0.7 & .871 & 32.11 & 29.58 & 1.0 & .807 & 32.13 & 28.32 \\
\textbf{PASG} & medium & \textbf{0.7} & .953 & \textbf{33.87} & \textbf{32.87} & \textbf{0.7} & .945 & \textbf{32.69} & \textbf{31.57} \\
\midrule
Uniform (TCM) & bad & 1.3 & .926 & 24.08 & 23.25 & 1.3 & .936 & 24.35 & 23.61 \\
DPICT & bad & \textbf{0.5} & \textbf{.998} & 29.92 & 29.88 & \textbf{0.5} & \textbf{.998} & 29.48 & 29.45 \\
CTC & bad & 0.7 & .990 & 31.06 & 30.87 & 0.7 & .984 & 30.92 & 30.62 \\
VaM-PIC$^{\dagger}$ & bad & 0.7 & .981 & 32.14 & 31.76 & 0.7 & .953 & 32.18 & 31.23 \\
\textbf{PASG} & bad & \textbf{0.5} & .984 & \textbf{35.35} & \textbf{34.97} & \textbf{0.5} & .984 & \textbf{34.65} & \textbf{34.28} \\
\bottomrule
\end{tabular}
\caption{Matched-airtime erasure results on Kodak-24 ($100$ trials/image/channel): $T_{28}$ (budget for $Q_{\rm gray}\!\ge\!28$\,dB) and Succ., $Q_{\rm succ}$, $Q_{\rm gray}$ at $1.0R_0$. $^{\dagger}$Non-nested oracle upper bound.}
\label{tab:erasure}
\end{table*}

Table~\ref{tab:erasure} compares all five methods under identical transport conditions and budget $B=\alpha R_0(i,c)$, where Uniform (TCM) isolates ROI-first scheduling on the same frozen backbone and DPICT, CTC, and VaM-PIC assess cross-codec competitiveness.

Without protection, no method reaches $T_{28}$ by $1.3R_0$. With matched-medium protection, PASG and CTC both reach $T_{28}$ at $0.7R_0$, while DPICT needs $1.0R_0$ on PER~0.15 and does not reach the threshold on GE severe. With matched-bad protection, PASG and DPICT reach it at $0.5R_0$, ahead of CTC and VaM-PIC at $0.7R_0$ and uniform at $1.3R_0$.

At $1.0R_0$ under medium protection, PASG's common-gray hi-ROI quality ($Q_{\rm gray}$) exceeds DPICT by $4.50$/$4.05$\,dB and CTC by $3.04$/$2.36$\,dB on PER~0.15/GE severe. Under bad protection, the corresponding margins are $5.10$/$4.84$\,dB over DPICT and $4.10$/$3.66$\,dB over CTC. Paired $95\%$ confidence intervals over the $24$ image-level mean differences exclude zero in all eight comparisons. The success-conditioned columns ($Q_{\rm succ}$) preserve PASG's lead, confirming that the ROI gain holds independently of the common-gray assignment.

These results confirm that semantic ordering substantially improves early ROI recovery under packet erasures at the cost of full-image fidelity. Additional PER~$0.30$ results, full-image PSNR, and failure diagnostics appear in the Appendix (Tables~\ref{tab:per030-erasure}--\ref{tab:supp-exp3}).

\paragraph{Real-link validation.}
We implement the full stack using real USR-LG206-L-H20 LoRa modules under the deployed configuration. We use TCM with $\lambda=0.0025$ and transmit a $222$-byte entropy payload with a $10$-byte header in each $232$-byte physical frame. The full radio configuration and additional link campaigns are provided in the Appendix (Tables~\ref{tab:lora_config} and~\ref{tab:hw-weak0725}). We interleave all $24$ Kodak images and five protection policies over the same weak link, with a mean SNR of $3.5$\,dB and an RSSI of ${-}103$\,dBm. Fixed windowed UEP uses a predetermined per-class retry profile, whereas adaptive UEP selects among retry profiles using window-level SNR/RSSI feedback.

\begin{table}[!tb]
\centering
\small
\setlength{\tabcolsep}{3pt}
\begin{tabular}{@{}lccccc@{}}
\toprule
 & & \multicolumn{3}{c}{\% of own airtime} & \\
\cmidrule(lr){3-5}
Policy & Succ. & $25$ & $50$ & $75$ & Final \\
\midrule
Uniform              & 0.92 & 22.34 & 24.75 & 25.66 & 27.60 \\
\;+ windowed UEP     & 1.00 & 22.43 & 25.41 & 26.79 & 29.41 \\
ROI-first            & 1.00 & 23.54 & 27.89 & 28.35 & 28.68 \\
\;+ windowed UEP     & 1.00 & 23.89 & \textbf{28.13} & \textbf{28.97} & 29.41 \\
\;+ adaptive UEP     & 1.00 & \textbf{24.03} & \textbf{28.13} & 28.65 & \textbf{29.43} \\
\bottomrule
\end{tabular}
\caption{Real LoRa mean hi-ROI PSNR (dB) on Kodak-24 at $25\%$/$50\%$/$75\%$ airtime and final reception (completion rate Succ.; certified prefixes use~\eqref{eq:meanfill}, failures use $\hat z$-only fallback).}
\label{tab:hw}
\end{table}

Table~\ref{tab:hw} shows that ROI-first delivery advances useful ROI quality earlier rather than increasing the final reconstruction ceiling. At half the airtime, ROI-first delivery outperforms uniform delivery by $+2.72$\,dB when both use windowed UEP (paired $95\%$ CI $[+1.99,+3.40]$) and by $+3.14$\,dB when neither is protected ($[+2.47,+3.79]$). At $75\%$ airtime, the unprotected gain remains $+2.70$\,dB ($[+1.95,+3.66]$). Once both protected transmissions complete, uniform and ROI-first reach the same endpoint. Windowed UEP removes the reconstruction failures observed without protection, and adaptive UEP gives the highest final mean quality.

\subsection{Cross-Backbone}
\label{sec:cross}

PASG requires an exposed acyclic entropy order, deterministic replay, and an interface for independently framing or re-encoding groups. Table~\ref{tab:crossbb} assesses applicability across TCM \cite{liu2023tcm}, MLIC++ \cite{jiang2025mlicpp}, WACNN \cite{zou2022devil}, and HPCM \cite{hpcm2025}.

\begin{table}[!tb]
\centering
\small
\setlength{\tabcolsep}{2.4pt}
\begin{tabular}{@{}lllrr@{}}
\toprule
Backbone & Scope & Adapt. & $\Delta$hi & $\Delta$global \\
\midrule
TCM & E2E & None & $+6.1$--$+7.1$ & $-2.5$--$-2.0$ \\
MLIC++ & E2E & Interface & $+4.7$--$+5.3$ & $-2.1$--$-1.4$ \\
WACNN & E2E & Structural & $+6.8$ & $-3.9$ \\
HPCM & Root probe & Root order & $+0.77^{*}$ & $+0.00^{*}$ \\
\bottomrule
\end{tabular}
\caption{Cross-backbone BD-PSNR vs.\ uniform (TCM/MLIC++ on K/D/C; WACNN/HPCM on Kodak). $^{*}$HPCM: pointwise root probe at $0.0286$ vs.\ $0.0277$\,bpp.}
\label{tab:crossbb}
\end{table}

TCM, MLIC++, and WACNN support end-to-end evaluation, with MLIC++ requiring an interface adaptation and WACNN removing support-attention from its entropy networks without retraining ($+2.3\%$ bitrate: $0.664$ vs.\ $0.649$\,bpp; $-0.02$\,dB: $35.88$ vs.\ $35.90$\,dB at full reception). HPCM permits only a root-level probe under its hierarchical entropy model. Because adaptation, dataset coverage, and metrics differ, rows should not be read as cross-codec rankings.

\subsection{ROI Evaluation Fairness}
\label{sec:downstream}

Because MDSAM defines both the transmission schedule and the primary ROI metric, we test whether the reported advantage persists under independent rulers. Table~\ref{tab:deepgaze} replaces the MDSAM ruler with DeepGaze IIE under the same erasure setting. PASG remains the earliest method to reach the usability threshold and preserves the largest success-conditioned hi-ROI quality, indicating that the gain is not tied to the saliency model used for scheduling.

\begin{table}[!tb]
\centering
\small
\setlength{\tabcolsep}{4pt}
\begin{tabular}{@{}lcccc@{}}
\toprule
Ruler / metric & DPICT & CTC & VaM$^{\dagger}$ & PASG \\
\midrule
MDSAM~~$T_{28}\!\downarrow$ & $0.5$ & $0.7$ & $0.7$ & $\mathbf{0.5}$ \\
MDSAM~~$Q_{\rm succ}\!\uparrow$ & $29.92$ & $31.06$ & $32.14$ & $\mathbf{35.35}$ \\
DeepGaze~~$T_{28}\!\downarrow$ & $0.7$ & $0.7$ & $0.7$ & $\mathbf{0.5}$ \\
DeepGaze~~$Q_{\rm succ}\!\uparrow$ & $29.23$ & $30.36$ & $31.52$ & $\mathbf{36.50}$ \\
\bottomrule
\end{tabular}
\caption{PER~$0.15$ (bad protection) under MDSAM and DeepGaze IIE rulers ($T_{28}$ in $R_0$; $Q_{\rm succ}$ at $1.0R_0$; $^{\dagger}$oracle).}
\label{tab:deepgaze}
\end{table}

We further evaluate PASG against human COCO annotations and downstream object detection (Faster R-CNN R50-FPN v2 on COCO-500), neither of which is used by the scheduler. As shown in Table~\ref{tab:coco-fairness}, rescoring ROI-PSNR over human object boxes at the $25\%$-airtime prefix still gives PASG a $+4.65$\,dB gain over uniform delivery (converging to the same endpoint at full reception), and under matched-airtime erasures PASG+UEP consistently achieves the highest detection AP ($0.107$ vs.\ $0.064$ on PER~$0.15$; $0.137$ vs.\ $0.069$ on GE severe). Thus, the ROI-first advantage reflects content-aware packet ordering rather than mask reuse.

\begin{table}[!tb]
\centering
\small
\setlength{\tabcolsep}{2.8pt}
\begin{tabular}{@{}lcccc@{}}
\toprule
\multicolumn{5}{@{}l}{\emph{(a) Clean-channel ROI-PSNR (25\% airtime)}} \\
\multicolumn{2}{@{}l}{Scored region} & Uniform & PASG & $\Delta$ \\
\midrule
\multicolumn{2}{@{}l}{MDSAM mask (scheduler)} & $19.06$ & $32.02$ & $+12.96$ \\
\multicolumn{2}{@{}l}{Human COCO boxes}       & $18.76$ & $23.41$ & $+4.65$ \\
\multicolumn{2}{@{}l}{Full image}             & $20.53$ & $22.55$ & $+2.02$ \\
\midrule
\multicolumn{5}{@{}l}{\emph{(b) Erasure detection AP (Faster R-CNN)}} \\
Channel & Unif. & Unif.+UEP & PASG & PASG+UEP \\
\midrule
PER $0.15$ & $0.063$ & $0.064$ & $0.083$ & $\mathbf{0.107}$ \\
PER $0.30$ & $0.062$ & $0.062$ & $0.065$ & $\mathbf{0.068}$ \\
GE severe  & $0.067$ & $0.069$ & $0.108$ & $\mathbf{0.137}$ \\
\bottomrule
\end{tabular}
\caption{COCO-500 evaluation independent of MDSAM: (a) clean-channel ROI-PSNR at $25\%$ airtime; (b) Faster R-CNN AP under erasures ($100$ trials/image).}
\label{tab:coco-fairness}
\end{table}

\section{Conclusion}

This paper proposes PASG, a retraining-free method that converts a frozen learned image codec into an ROI-first, packet-progressive stream for packet-erasure channels. It addresses the autoregressive dependency problem through a deterministic replay mechanism that keeps entropy-coding states synchronized between the encoder and receiver, guaranteeing bit-exact decoding of every completely received valid prefix. By scheduling replay-valid groups in saliency order and protecting prefix-critical streams through matched-airtime retransmission, PASG consistently accelerates ROI usability over uniform delivery and outperforms trained progressive codecs in hi-ROI PSNR under erasures. PASG extends across multiple codec backbones without retraining. Its TCM-based implementation is further validated on a real LoRa link. At full reception, PASG recovers essentially the same operating point as the original codec.

\section*{Acknowledgments}
This work was supported in part by the National Natural Science Foundation of China under Grants No. 62132004, 62572113, and 62572109, in part by the Central Government Guided Local Science and Technology Development Fund Project of LiaoNing under Grant No. 2025JH6/101100009, in part by the Young and Middle-Aged Leading Talents in Technological Innovation of Shenyang under Grant No. RC231173, in part by the Fundamental Research Funds for the Central Universities under Grants No. N26QNR005, and in part by the Aeronautical Science Foundation of China under Grant No. 20230026050001.

\bibliography{references}

\clearpage
\appendix
\setcounter{table}{0}
\setcounter{figure}{0}
\setcounter{algorithm}{0}
\renewcommand{\thetable}{S\arabic{table}}
\renewcommand{\thefigure}{S\arabic{figure}}
\makeatletter\renewcommand{\thealgorithm}{S\arabic{algorithm}}\makeatother

\section{Appendix}

\subsection{Backbone Applicability and Evidence Scope}
\label{sec:s-scope}

Table~\ref{tab:backbone-scope} separates the demonstrated scope from the adaptation required for each backbone.

\begin{table}[!htbp]
\centering
\small
\setlength{\tabcolsep}{3pt}
\begin{tabular}{@{}llll@{}}
\toprule
Backbone & Scope & Datasets & Adaptation \\
\midrule
TCM & Full PASG + erasures + LoRa & K/D/C & None \\
MLIC++ & E2E progressive & K/D/C & Interface \\
WACNN & E2E progressive & Kodak & Structural \\
HPCM & Root-order probe & Kodak & Root access \\
\bottomrule
\end{tabular}
\caption{Backbone evidence scope. K/D/C denote Kodak, DIV2K, and CLIC. All evaluated weights remain frozen.}
\label{tab:backbone-scope}
\end{table}

TCM provides the full packet-erasure and real-link validation. MLIC++ exposes its entropy dependencies through an interface adaptation. WACNN removes support attention from its entropy-parameter networks while retaining its analysis and synthesis transforms; at full reception on Kodak-24, removing support attention slightly increases bitrate by $+2.3\%$ ($0.664$ vs.\ $0.649$\,bpp for native WACNN) with negligible impact on reconstruction quality ($-0.02$\,dB: $35.88$ vs.\ $35.90$\,dB). HPCM supplies a root-level feasibility probe. Main-text Table~\ref{tab:crossbb} reports BD-PSNR for TCM, MLIC++, and WACNN, whereas the HPCM row is a pointwise comparison at nearby rates. These rows represent distinct evidence levels, and each result is interpreted within its backbone.

\subsection{Implementation and Reproducibility Details}
\label{sec:s1}
The main text defines the frozen TCM configuration, saliency partition, data groups, transmission order, and protection classes. This section records the additional implementation details needed for deterministic reproduction.

\paragraph{Computing infrastructure.}
All simulation and codec-evaluation experiments run on a single NVIDIA A100-SXM4-80GB GPU under Ubuntu 20.04.6 LTS, using Python 3.9, PyTorch 2.8.0 (CUDA 12.8), and CompressAI 1.2.8. The real-link experiments additionally use the LoRa terminals specified in the Hardware Evaluation subsection.

\paragraph{Deterministic replay, framing, and numerical protocol.}
Encoder and receiver use identical integer-CDF construction, replay order, symbol order, numerical precision, and quantized conditional means. A data group is accepted only when all of its frames pass the integrity check. Symbols in accepted replay-valid groups are decoded bit-exactly, whereas unavailable positions remain mean-filled. Deterministic PCG64 keys generate the simulated traces.

\paragraph{Operational pipeline.}
Algorithm~\ref{alg:pasg} summarizes the PASG sender and receiver. For each group, both sides reconstruct the same replay state, ensuring identical entropy tables and synchronized rANS coding.

\begin{algorithm}[t]
\caption{PASG operational pipeline}
\label{alg:pasg}
\begin{algorithmic}[1]
\Require image $x$, frozen codec, saliency map, window size $W$,
protection profile $N(\cdot)$

\Procedure{EncodeAndSend}{}
\State obtain latent $y$ and entropy-code the hyperprior $\hat z$
\State partition spatial tiles into high-, mid-, and low-saliency regions
and construct the ROI-first schedule $\Pi$
\State serialize the header and priority stream; set $A\gets\varnothing$
\For{each group $F\in\Pi$}
  \State build replay tensor $\mathcal R_A$ from committed values and
  quantized conditional means
  \State derive the integer entropy tables, quantize $y$ on $F$ against
  the predicted means, and independently rANS-code the symbols
  \State $A\gets A\cup F$
\EndFor
\State segment all streams into CRC-protected frames and assign
$P0c/P0s/P1/P2$
\For{each transmission window of at most $W$ frames}
  \State transmit the window and retransmit eligible missing frames
  under $N(\cdot)$, tail-dropping unsent $P2$ frames
\EndFor
\EndProcedure

\Procedure{ReceiveAndReconstruct}{}
\State retain complete CRC-valid streams; recover the control streams
and $\hat z$, or declare failure
\State rebuild $\Pi$ and let $\Pi^\star$ be its longest complete
(replay-valid) prefix
\State $A\gets\varnothing$
\For{each group $F\in\Pi^\star$}
  \State rebuild $\mathcal R_A$ and the same entropy tables
  \State rANS-decode $F$; $A\gets A\cup F$
\EndFor
\State mean-fill positions outside $A$
\State \Return $\hat x=g_s(\mathcal R_A)$
\EndProcedure
\end{algorithmic}
\end{algorithm}

\subsection{Channel Model, Packet Traces, and Airtime Matching}
\label{sec:s2}
\paragraph{Channel parameters and trace construction.}
Table~\ref{tab:channel-params} specifies the two memoryless channels and the GE severe burst channel. We set the global seed to $20260715$. For image stem $s$ and trial $t$, we take the first 64 bits of
\(\operatorname{SHA256}(\texttt{20260715}|s|\texttt{trial}t)\) as the entropy of a NumPy \texttt{SeedSequence}, where $t$ is written as a four-digit zero-padded decimal (for example, \texttt{trial0007}). The channel identifier (0 for PER~$0.15$, 1 for PER~$0.30$, and 2 for GE severe) is its spawn key. The resulting PCG64 stream generates a deterministic erasure sequence. Every method's $j$-th data-transmission slot reads the same $j$-th erasure indicator, irrespective of packet semantics or the total number of slots that method consumes. Thus each $(\text{image},\text{channel},\text{trial})$ defines one shared trace and every reported method comparison is paired. For GE severe, the initial state is drawn from the stationary distribution, whose bad-state probability is $0.10/(0.10+0.30)=0.25$.

The main-text airtime anchor $R_0(i,c)$ is frozen from the same recipe. It is the mean full-session airtime of the no-retry TCM arms over the first $30$ of the $100$ trials (trials $0$--$29$), counting one transmission of every data packet plus the associated per-window control airtime and no retransmissions. Because a no-retry pass sends the same packets once each under the same window-slot structure, PASG and TCM uniform have identical no-retry airtime on each trace. The resulting per-$(\text{image},\text{channel})$ anchors are computed once and reused verbatim by all erasure experiments.

\begin{table}[!htbp]
\centering
\small
\begin{tabular}{@{}p{0.34\linewidth}p{0.60\linewidth}@{}}
\toprule
Item & Frozen value \\
\midrule
Memoryless channels & PER $0.15$ and $0.30$ \\
GE transitions & $p_{g\to b}=0.10$, $r_{b\to g}=0.30$ \\
GE state erasures & $\mathrm{PER}_g=0.02$, $\mathrm{PER}_b=0.70$ \\
GE initial state & stationary distribution \\
Trials & 100 per image and channel \\
$R_0$ anchor & no-retry mean over trials $0$--$29$ \\
Trace generator & deterministic PCG64 \\
Global seed & $20260715$ \\
Pairing & identical data-slot trace for all methods \\
Airtime accounting & data, lossless feedback, and retransmissions \\
\bottomrule
\end{tabular}
\caption{Channel and trace parameters used in the primary erasure suite.}
\label{tab:channel-params}
\end{table}

\paragraph{Protection classes.}
Table~\ref{tab:blank-retry} specifies the total number of sends for each packet class under the good, medium, and bad profiles. Retransmissions do not increase the comparison budget: their airtime is funded by dropping packets from the late $P2$ tail. Thus all methods compared within a trial share the same absolute airtime limit and erasure trace.

For the VaM-PIC oracle analysis, \emph{Protocol A} evaluates each codec at budget fraction $f$ of its own single-send endpoint airtime $R_0$. \emph{Protocol B} instead gives every codec the absolute airtime $fR_0^{\mathrm{PASG}}$. PASG is identical under the two protocols because its own anchor is $R_0^{\mathrm{PASG}}$.

\begin{table}[!htbp]
\centering
\small
\begin{tabular}{lcccc}
\toprule
Profile & $P0c$ & $P0s$ & $P1$ & $P2$ \\
\midrule
Good     & 1 & 1 & 1 & 1 \\
Medium   & 3 & 3 & 2 & 1 \\
Bad      & 4 & 4 & 2 & 1 \\
\bottomrule
\end{tabular}
\caption{Total sends per packet, including the first transmission.}
\label{tab:blank-retry}
\end{table}

\paragraph{Protection class mapping.}
\label{sec:s2-mapping}
All methods use the same $232$-byte frame, retry profiles, windowed transport, tail-dropping rule, airtime limit, and erasure trace. Table~\ref{tab:protection-mapping} records the codec-specific class mapping.

\begin{table}[!htbp]
\centering
\footnotesize
\setlength{\tabcolsep}{3pt}
\begin{tabular}{@{}lp{0.66\linewidth}@{}}
\toprule
Codec & Protection class assignment rule \\
\midrule
PASG, TCM uniform &
  $P0c$: control streams, $\hat z$, and region roots;
  $P0s/P1/P2$: remaining high/mid/low groups. \\
\midrule
DPICT, CTC &
  Root layer $\to P0c$; remaining native progressive layers are split
  in order across $P0s/P1/P2$. \\
\midrule
VaM-PIC (oracle) &
  Cumulative payload quantiles matched to PASG's frozen per-class shares. \\
\bottomrule
\end{tabular}
\caption{Protection-class mapping used with the shared retry profiles in Table~\ref{tab:blank-retry}.}
\label{tab:protection-mapping}
\end{table}

PASG and TCM uniform share the same 15 groups and class assignments. PASG uses region-major order and Uniform uses slice-major order. External codecs retain their native progressive order. Retransmissions replace unsent $P2$ packets from the tail of each method's schedule.

\paragraph{Cross-codec operating-point ledger.}

Table~\ref{tab:operating-points} reports the endpoint and airtime quantities needed to interpret the fixed-radio-budget comparison.

\begin{table*}[!t]
\centering
\small
\setlength{\tabcolsep}{4pt}
\begin{tabular}{@{}lrrrrll@{}}
\toprule
Method & bpp & PSNR & Packets & Natural airtime & Evaluation anchor & Order \\
\midrule
\textbf{PASG} & 0.893 & 38.01 & 207 & 130.9\,s & $R_0(i,c)$ & ROI-first \\
Uniform (TCM) & 0.893 & 38.01 & 207 & 130.9\,s & $R_0(i,c)$ & Slice-major \\
DPICT & 1.424 & 38.75 & 316 & 216.6\,s & $R_0(i,c)$ & Native progressive \\
CTC & 1.376 & 39.03 & 305 & 201.2\,s & $R_0(i,c)$ & Native progressive \\
VaM-PIC$^{\dagger}$ & 0.624 & 35.08 & 139 & 91.6\,s & $R_0(i,c)$ (Protocol B) & Native levels \\
\bottomrule
\end{tabular}
\caption{Kodak-24 mean operating points. PSNR is full-image endpoint quality. Airtime includes data and window-control frames. $^{\dagger}$Oracle treatment of the non-nested VaM-PIC levels.}
\label{tab:operating-points}
\end{table*}

For each image $i$ and channel $c$, $R_0(i,c)$ is the mean no-retry TCM airtime over anchor trials 0--29. Every primary comparison uses $B=\alpha R_0(i,c)$ with $\alpha\in\{0.3,0.5,0.7,1.0,1.3\}$. 130.9\,s is the descriptive Kodak/channel mean. All methods use 222-byte payloads in 232-byte physical frames and share the transport settings in Table~\ref{tab:blank-retry}.

The ledger makes endpoint heterogeneity explicit. Main-text Table~\ref{tab:erasure} estimates utility under a fixed radio budget. Clean-channel rate--distortion curves characterize codec efficiency across rates. The primary VaM-PIC comparison uses Protocol~B (the shared TCM/PASG anchor), while Protocol~A in Table~\ref{tab:supp-exp3} uses VaM-PIC's own airtime anchor.

\paragraph{Statistical unit.}
\label{sec:s2-statunit}
Metric definitions and failed-trial handling follow main-text Table~\ref{tab:erasure}. For uncertainty, trials are first averaged within each image to obtain an image-level paired method difference. Paired bootstrap resampling is then performed over images with 10,000 replicates and two-sided 95\% intervals. Repeated trials therefore do not enter the bootstrap as independent images.

Cross-codec intervals are collected in Table~\ref{tab:ci-all}. Clean-channel BD-PSNR values are per-dataset curve integrals over shared rate support. The paired interval for the principal real-link comparison is reported in the Hardware Evaluation subsection.

\subsection{Primary Erasure Results and Fair Cross-Codec Evaluation}
\label{sec:s3}
\paragraph{Common-gray primary comparison.}
Table~\ref{tab:per030-erasure} extends the main-text comparison to PER~$0.30$ with all five methods, and Table~\ref{tab:ci-all} collects the paired bootstrap intervals ($10{,}000$ replicates, two-sided $95\%$, image-level protocol) for all twelve protected cross-codec comparisons at $1.0R_0$, including the eight quoted in the main text. At PER~$0.30$, PASG's common-gray hi-ROI advantage excludes zero against DPICT under both protections and against CTC under bad protection, while PASG and CTC are statistically indistinguishable under medium protection ($-0.07$\,dB, CI $[-1.31,+1.00]$).

\begin{table}[!htbp]
\centering
\small
\setlength{\tabcolsep}{2pt}
\begin{tabular}{@{}llrrrr@{}}
\toprule
Method & Protection & $T_{28}\!\downarrow$ & Succ.$\uparrow$ & $Q_{\rm succ}\!\uparrow$ & $Q_{\rm gray}\!\uparrow$ \\
\midrule
Uniform (TCM) & medium & $>$1.3 & .722 & 23.15 & 20.18 \\
DPICT & medium & $>$1.3 & \textbf{.885} & 22.67 & 21.49 \\
CTC & medium & $>$1.3 & .676 & \textbf{27.97} & \textbf{22.94} \\
VaM-PIC$^{\dagger}$ & medium & $>$1.3 & .359 & 31.64 & 19.34 \\
\textbf{PASG} & medium & $>$1.3 & .720 & 26.93 & 22.87 \\
\midrule
Uniform (TCM) & bad & 1.3 & .893 & 24.32 & 23.02 \\
DPICT & bad & $>$1.3 & \textbf{.961} & 26.23 & 25.69 \\
CTC & bad & $>$1.3 & .886 & 29.03 & 27.12 \\
VaM-PIC$^{\dagger}$ & bad & $>$1.3 & .721 & 31.59 & 26.23 \\
\textbf{PASG} & bad & \textbf{1.0} & .888 & \textbf{31.21} & \textbf{29.07} \\
\bottomrule
\end{tabular}
\caption{PER~$0.30$ cross-codec comparison using the metrics and failed-trial handling of main-text Table~\ref{tab:erasure} ($100$ trials per image/channel). $^{\dagger}$Oracle upper bound for the non-nested VaM-PIC streams. Oracle rows are excluded from best-value bolding. Codec-specific fallback variants appear in Tables~\ref{tab:supp-exp1} and~\ref{tab:supp-exp3}.}
\label{tab:per030-erasure}
\end{table}

\begin{table}[!htbp]
\centering
\scriptsize
\setlength{\tabcolsep}{2.5pt}
\renewcommand{\arraystretch}{1.05}
\begin{tabular}{@{}lcc@{}}
\toprule
Setting & $\Delta$ vs. DPICT & $\Delta$ vs. CTC \\
\midrule
PER .15, Med. & $4.50\,[2.48,6.52]$ & $3.04\,[1.01,5.08]$ \\
GE sev., Med. & $4.05\,[2.17,5.94]$ & $2.36\,[0.39,4.32]$ \\
PER .30, Med. & $1.38\,[0.48,2.16]$ & $-0.07\,[-1.31,1.00]$ \\
\midrule
PER .15, Bad  & $5.10\,[2.80,7.40]$ & $4.10\,[1.87,6.33]$ \\
GE sev., Bad  & $4.84\,[2.65,7.03]$ & $3.66\,[1.51,5.81]$ \\
PER .30, Bad  & $3.38\,[1.47,4.94]$ & $1.95\,[0.11,3.50]$ \\
\bottomrule
\end{tabular}
\caption{Paired common-gray hi-ROI mean differences and 95\% bootstrap confidence intervals at $1.0R_0$. All comparisons under PER~.15 and GE severe exclude zero. Three of four comparisons under PER~.30 exclude zero.}
\label{tab:ci-all}
\end{table}

\paragraph{PASG and TCM Uniform.}
The following same-codec Table~\ref{tab:supp-exp1} isolates scheduling and protection while holding the frozen TCM codec, framing, completion rule, traces, and airtime fixed. Its historical $\mathrm{PSNR}_{\rm fa}$ columns use the predefined TCM fallback and are therefore valid for PASG--uniform causal diagnosis, not for cross-codec ranking.

\begin{table*}[!t]
\centering
\small
\setlength{\tabcolsep}{3.0pt}
\begin{tabular}{llrrrrrrrrrr}
\toprule
 & & \multicolumn{5}{c}{hi-ROI PSNR$_{\mathrm{fa}}$} & \multicolumn{5}{c}{full-image PSNR$_{\mathrm{fa}}$} \\
\cmidrule(lr){3-7}\cmidrule(lr){8-12}
Channel & Arm & $0.3$ & $0.5$ & $0.7$ & $1.0$ & $1.3$ & $0.3$ & $0.5$ & $0.7$ & $1.0$ & $1.3$ \\
\midrule
\multirow{6}{*}{PER 0.15} & PASG good & $21.04$ & $21.02$ & $21.03$ & $21.06$ & $21.06$ & $21.94$ & $21.92$ & $21.93$ & $21.95$ & $21.94$ \\
 & PASG medium & $24.28$ & $28.57$ & $29.52$ & $33.27$ & $34.88$ & $22.26$ & $22.55$ & $22.61$ & $25.89$ & $28.12$ \\
 & PASG bad & $24.43$ & $29.37$ & $30.54$ & $35.13$ & $36.92$ & $22.28$ & $22.64$ & $22.80$ & $26.85$ & $29.53$ \\
 & Uniform (TCM) good & $21.01$ & $21.00$ & $20.99$ & $21.04$ & $21.05$ & $21.94$ & $21.93$ & $21.92$ & $21.92$ & $21.92$ \\
 & Uniform (TCM) medium & $22.52$ & $23.35$ & $22.23$ & $23.74$ & $34.72$ & $22.39$ & $22.19$ & $20.70$ & $20.98$ & $28.18$ \\
 & Uniform (TCM) bad & $22.59$ & $23.51$ & $22.41$ & $23.96$ & $36.89$ & $22.41$ & $22.26$ & $20.76$ & $21.16$ & $29.57$ \\
\midrule
\multirow{6}{*}{PER 0.30} & PASG good & $20.86$ & $20.86$ & $20.86$ & $20.86$ & $20.86$ & $21.91$ & $21.91$ & $21.91$ & $21.91$ & $21.91$ \\
 & PASG medium & $21.75$ & $23.72$ & $24.66$ & $25.25$ & $26.48$ & $21.99$ & $22.21$ & $22.22$ & $22.59$ & $23.88$ \\
 & PASG bad & $22.09$ & $25.92$ & $28.21$ & $30.06$ & $32.57$ & $22.04$ & $22.45$ & $22.64$ & $23.62$ & $26.36$ \\
 & Uniform (TCM) good & $20.86$ & $20.86$ & $20.86$ & $20.86$ & $20.86$ & $21.91$ & $21.91$ & $21.91$ & $21.91$ & $21.91$ \\
 & Uniform (TCM) medium & $21.42$ & $22.35$ & $22.21$ & $22.49$ & $26.48$ & $22.02$ & $22.27$ & $21.78$ & $21.67$ & $23.82$ \\
 & Uniform (TCM) bad & $21.62$ & $23.04$ & $23.03$ & $23.93$ & $32.32$ & $22.06$ & $22.56$ & $21.87$ & $21.85$ & $26.23$ \\
\midrule
\multirow{6}{*}{GE severe} & PASG good & $21.28$ & $21.29$ & $21.27$ & $21.37$ & $21.37$ & $21.97$ & $21.93$ & $21.94$ & $21.99$ & $21.97$ \\
 & PASG medium & $24.35$ & $28.30$ & $29.27$ & $32.04$ & $33.67$ & $22.25$ & $22.53$ & $22.66$ & $25.23$ & $27.35$ \\
 & PASG bad & $24.49$ & $29.24$ & $30.55$ & $34.43$ & $36.42$ & $22.27$ & $22.64$ & $22.94$ & $26.34$ & $29.16$ \\
 & Uniform (TCM) good & $21.21$ & $21.09$ & $21.06$ & $21.29$ & $21.32$ & $21.98$ & $21.92$ & $21.85$ & $21.95$ & $21.96$ \\
 & Uniform (TCM) medium & $22.60$ & $23.20$ & $22.24$ & $23.74$ & $33.49$ & $22.39$ & $22.09$ & $20.76$ & $21.24$ & $27.41$ \\
 & Uniform (TCM) bad & $22.64$ & $23.38$ & $22.33$ & $24.19$ & $36.34$ & $22.41$ & $22.19$ & $20.75$ & $21.46$ & $29.21$ \\
\bottomrule
\end{tabular}
\caption{Same-codec causal study: failure-aware hi-ROI and full-image PSNR (dB) of all six arms at budget fractions $0.3$--$1.3\times R_0$ (100 trials per image and channel, Kodak-24). The nonmonotonic mid-budget behavior of the uniform full-image columns is discussed in the accompanying text.}
\label{tab:supp-exp1}
\end{table*}

In Table~\ref{tab:supp-exp1} the uniform full-image columns dip at mid budgets (22.39 at $0.3R_0$ vs 20.70 at $0.7R_0$, PER 0.15 medium). This is expected: a partially decoded latent subset can reconstruct worse than its conditional-mean completion, so partial reconstructions need not improve monotonically. Protected PASG is monotone in the aggregate on the tested grids. We make no claim of per-trial monotonicity.

\paragraph{DPICT, CTC, and VaM-PIC.}
Tables~\ref{tab:supp-exp2} and~\ref{tab:supp-exp3} report the complete sweeps using codec-specific fallback reconstructions. Primary cross-codec claims instead use the common flat-gray reconstruction in Table~\ref{tab:per030-erasure}.

\begin{table*}[!t]
\centering
\small
\setlength{\tabcolsep}{3.0pt}
\begin{tabular}{llrrrrrrrrrr}
\toprule
 & & \multicolumn{5}{c}{hi-ROI PSNR$_{\mathrm{fa}}$} & \multicolumn{5}{c}{full-image PSNR$_{\mathrm{fa}}$} \\
\cmidrule(lr){3-7}\cmidrule(lr){8-12}
Channel & Arm & $0.3$ & $0.5$ & $0.7$ & $1.0$ & $1.3$ & $0.3$ & $0.5$ & $0.7$ & $1.0$ & $1.3$ \\
\midrule
\multirow{6}{*}{PER 0.15} & DPICT good & $15.61$ & $15.61$ & $15.61$ & $15.61$ & $15.61$ & $16.45$ & $16.45$ & $16.45$ & $16.45$ & $16.45$ \\
 & DPICT medium & $24.35$ & $27.19$ & $27.88$ & $28.37$ & $28.45$ & $25.00$ & $27.81$ & $28.47$ & $28.98$ & $29.06$ \\
 & DPICT bad & $24.76$ & $28.26$ & $29.21$ & $29.88$ & $29.98$ & $25.38$ & $28.81$ & $29.73$ & $30.41$ & $30.52$ \\
 & CTC good & $14.34$ & $14.35$ & $14.35$ & $14.35$ & $14.35$ & $14.72$ & $14.72$ & $14.72$ & $14.72$ & $14.72$ \\
 & CTC medium & $20.81$ & $26.75$ & $29.08$ & $29.83$ & $29.98$ & $21.15$ & $27.17$ & $29.56$ & $30.33$ & $30.49$ \\
 & CTC bad & $20.96$ & $27.31$ & $29.84$ & $30.87$ & $31.09$ & $21.29$ & $27.70$ & $30.29$ & $31.34$ & $31.57$ \\
\midrule
\multirow{6}{*}{PER 0.30} & DPICT good & $13.84$ & $13.84$ & $13.84$ & $13.84$ & $13.84$ & $14.35$ & $14.35$ & $14.35$ & $14.35$ & $14.35$ \\
 & DPICT medium & $20.06$ & $21.32$ & $21.48$ & $21.49$ & $21.49$ & $20.89$ & $22.13$ & $22.29$ & $22.30$ & $22.30$ \\
 & DPICT bad & $21.34$ & $24.76$ & $25.51$ & $25.69$ & $25.70$ & $22.05$ & $25.44$ & $26.20$ & $26.38$ & $26.38$ \\
 & CTC good & $12.70$ & $12.70$ & $12.70$ & $12.70$ & $12.70$ & $13.00$ & $13.00$ & $13.00$ & $13.00$ & $13.00$ \\
 & CTC medium & $16.12$ & $20.42$ & $22.55$ & $22.93$ & $22.94$ & $16.39$ & $20.82$ & $23.03$ & $23.44$ & $23.45$ \\
 & CTC bad & $16.53$ & $22.58$ & $25.73$ & $27.12$ & $27.34$ & $16.77$ & $22.94$ & $26.18$ & $27.61$ & $27.84$ \\
\midrule
\multirow{6}{*}{GE severe} & DPICT good & $16.30$ & $16.31$ & $16.31$ & $16.31$ & $16.31$ & $17.15$ & $17.15$ & $17.15$ & $17.15$ & $17.15$ \\
 & DPICT medium & $24.05$ & $26.57$ & $27.13$ & $27.52$ & $27.58$ & $24.76$ & $27.23$ & $27.78$ & $28.17$ & $28.24$ \\
 & DPICT bad & $24.56$ & $28.00$ & $28.88$ & $29.45$ & $29.54$ & $25.20$ & $28.58$ & $29.44$ & $30.02$ & $30.12$ \\
 & CTC good & $15.58$ & $15.62$ & $15.62$ & $15.62$ & $15.62$ & $16.00$ & $16.03$ & $16.04$ & $16.04$ & $16.04$ \\
 & CTC medium & $21.25$ & $26.45$ & $28.45$ & $29.21$ & $29.34$ & $21.60$ & $26.88$ & $28.92$ & $29.71$ & $29.84$ \\
 & CTC bad & $21.35$ & $27.12$ & $29.48$ & $30.62$ & $30.82$ & $21.70$ & $27.53$ & $29.94$ & $31.11$ & $31.31$ \\
\bottomrule
\end{tabular}
\caption{DPICT and CTC failure-aware hi-ROI and full-image PSNR (dB) on the shared budget grid. PASG and TCM uniform in Table~\ref{tab:supp-exp1} use the same traces.}
\label{tab:supp-exp2}
\end{table*}

The official VaM-PIC implementation re-runs arithmetic coding for each quality level, so a lower-quality stream is not a byte prefix of the next level. The table therefore treats official levels as if they were nested while charging their true byte counts. This is an oracle upper bound, not a deployable packet stream.

\begin{table*}[!t]
\centering
\small
\setlength{\tabcolsep}{3.4pt}
\begin{tabular}{lllrrrrrrrrrr}
\toprule
 & & & \multicolumn{5}{c}{hi-ROI PSNR$_{\mathrm{fa}}$} & \multicolumn{5}{c}{full-image PSNR$_{\mathrm{fa}}$} \\
\cmidrule(lr){4-8}\cmidrule(lr){9-13}
Channel & Method & Arm & $0.3$ & $0.5$ & $0.7$ & $1.0$ & $1.3$ & $0.3$ & $0.5$ & $0.7$ & $1.0$ & $1.3$ \\
\midrule
\multirow{9}{*}{PER 0.15} & PASG (A=B) & good & $21.04$ & $21.02$ & $21.03$ & $21.06$ & $21.06$ & $21.94$ & $21.92$ & $21.93$ & $21.95$ & $21.94$ \\
 & PASG (A=B) & medium & $24.28$ & $28.57$ & $29.52$ & $33.27$ & $34.88$ & $22.26$ & $22.55$ & $22.61$ & $25.89$ & $28.12$ \\
 & PASG (A=B) & bad & $24.43$ & $29.37$ & $30.54$ & $35.13$ & $36.92$ & $22.28$ & $22.64$ & $22.80$ & $26.85$ & $29.53$ \\
 & VaM-PIC A & good & $12.51$ & $12.62$ & $12.70$ & $12.70$ & $12.70$ & $12.81$ & $12.93$ & $13.01$ & $13.01$ & $13.01$ \\
 & VaM-PIC A & medium & $12.52$ & $17.31$ & $23.11$ & $28.39$ & $29.58$ & $12.82$ & $17.42$ & $23.30$ & $28.77$ & $29.98$ \\
 & VaM-PIC A & bad & $12.52$ & $17.64$ & $24.06$ & $29.86$ & $31.76$ & $12.82$ & $17.74$ & $24.22$ & $30.19$ & $32.15$ \\
 & VaM-PIC B & good & $12.61$ & $12.70$ & $12.70$ & $12.70$ & $12.70$ & $12.91$ & $13.01$ & $13.01$ & $13.01$ & $13.01$ \\
 & VaM-PIC B & medium & $13.70$ & $24.77$ & $29.00$ & $29.58$ & $29.58$ & $13.95$ & $24.95$ & $29.38$ & $29.98$ & $29.98$ \\
 & VaM-PIC B & bad & $13.72$ & $25.75$ & $30.79$ & $31.76$ & $31.76$ & $13.97$ & $25.90$ & $31.13$ & $32.15$ & $32.15$ \\
\midrule
\multirow{9}{*}{PER 0.30} & PASG (A=B) & good & $20.86$ & $20.86$ & $20.86$ & $20.86$ & $20.86$ & $21.91$ & $21.91$ & $21.91$ & $21.91$ & $21.91$ \\
 & PASG (A=B) & medium & $21.75$ & $23.72$ & $24.66$ & $25.25$ & $26.48$ & $21.99$ & $22.21$ & $22.22$ & $22.59$ & $23.88$ \\
 & PASG (A=B) & bad & $22.09$ & $25.92$ & $28.21$ & $30.06$ & $32.57$ & $22.04$ & $22.45$ & $22.64$ & $23.62$ & $26.36$ \\
 & VaM-PIC A & good & $12.49$ & $12.50$ & $12.50$ & $12.50$ & $12.50$ & $12.79$ & $12.80$ & $12.80$ & $12.80$ & $12.80$ \\
 & VaM-PIC A & medium & $12.49$ & $12.92$ & $14.71$ & $18.29$ & $19.34$ & $12.79$ & $13.19$ & $14.97$ & $18.66$ & $19.73$ \\
 & VaM-PIC A & bad & $12.49$ & $13.17$ & $16.77$ & $22.62$ & $26.23$ & $12.79$ & $13.43$ & $16.95$ & $22.93$ & $26.63$ \\
 & VaM-PIC B & good & $12.50$ & $12.50$ & $12.50$ & $12.50$ & $12.50$ & $12.80$ & $12.80$ & $12.80$ & $12.80$ & $12.80$ \\
 & VaM-PIC B & medium & $12.51$ & $16.06$ & $18.75$ & $19.34$ & $19.34$ & $12.81$ & $16.32$ & $19.11$ & $19.73$ & $19.73$ \\
 & VaM-PIC B & bad & $12.51$ & $18.09$ & $24.12$ & $26.23$ & $26.23$ & $12.81$ & $18.29$ & $24.46$ & $26.63$ & $26.63$ \\
\midrule
\multirow{9}{*}{GE severe} & PASG (A=B) & good & $21.28$ & $21.29$ & $21.27$ & $21.37$ & $21.37$ & $21.97$ & $21.93$ & $21.94$ & $21.99$ & $21.97$ \\
 & PASG (A=B) & medium & $24.35$ & $28.30$ & $29.27$ & $32.04$ & $33.67$ & $22.25$ & $22.53$ & $22.66$ & $25.23$ & $27.35$ \\
 & PASG (A=B) & bad & $24.49$ & $29.24$ & $30.55$ & $34.43$ & $36.42$ & $22.27$ & $22.64$ & $22.94$ & $26.34$ & $29.16$ \\
 & VaM-PIC A & good & $12.55$ & $12.87$ & $13.15$ & $13.16$ & $13.16$ & $12.86$ & $13.19$ & $13.49$ & $13.50$ & $13.50$ \\
 & VaM-PIC A & medium & $12.57$ & $17.17$ & $22.58$ & $27.24$ & $28.32$ & $12.87$ & $17.32$ & $22.81$ & $27.65$ & $28.75$ \\
 & VaM-PIC A & bad & $12.57$ & $17.57$ & $23.74$ & $29.23$ & $31.23$ & $12.87$ & $17.69$ & $23.92$ & $29.59$ & $31.63$ \\
 & VaM-PIC B & good & $12.84$ & $13.15$ & $13.16$ & $13.16$ & $13.16$ & $13.15$ & $13.49$ & $13.50$ & $13.50$ & $13.50$ \\
 & VaM-PIC B & medium & $14.02$ & $24.08$ & $27.75$ & $28.32$ & $28.32$ & $14.30$ & $24.30$ & $28.16$ & $28.75$ & $28.75$ \\
 & VaM-PIC B & bad & $14.04$ & $25.25$ & $30.19$ & $31.23$ & $31.23$ & $14.32$ & $25.42$ & $30.56$ & $31.63$ & $31.63$ \\
\bottomrule
\end{tabular}
\caption{VaM-PIC oracle comparison: failure-aware hi-ROI and full-image PSNR (dB) at budget fractions $0.3$--$1.3$ under Protocols A (own-$R_0$) and B (absolute airtime $f\times R_0^{\mathrm{PASG}}$). PASG rows are protocol-independent. All VaM-PIC entries are oracle upper bounds (non-nested byte streams).}
\label{tab:supp-exp3}
\end{table*}

\subsection{Full-Reception Consistency, Packetization Overhead, and Completion Rules}
\label{sec:s4}
\paragraph{Measured full-reception endpoint fidelity.}
At full reception, all 15 PASG groups are committed and no latent position remains completion-filled. We directly compare the resulting reconstruction with the monolithic stock-TCM reconstruction using the same frozen model, input, device, and entropy precision on Kodak-24. The two paths are not expected to be elementwise identical because the encoder computes $\mu$ under different contexts: grouped PASG coding uses the corresponding group-specific replay state, whereas stock TCM uses the complete autoregressive state. The quantization rule $\hat y=\operatorname{round}(y-\mu)+\mu$ can therefore produce different synthesis latents. This is a deterministic context effect, not an rANS decoding error: each independently framed PASG stream is decoded losslessly under the same tables and symbol order, and independent rANS flushes affect the byte count but not the recovered symbols. Table~\ref{tab:full-reception} shows that the two paths nevertheless recover essentially the same rate--distortion operating point. Their mean PSNRs differ by only $+0.0020$\,dB, and the largest absolute per-image PSNR difference is $0.0139$\,dB. As a separate schedule-invariance check, changing the PASG saliency source among MDSAM, center, gradient, random, and oracle produces only a $0.0007$\,dB endpoint-PSNR spread and a $0.0002$\,bpp endpoint-rate spread.

\begin{table}[!htbp]
\centering
\small
\begin{tabular}{@{}p{0.64\linewidth}p{0.30\linewidth}@{}}
\toprule
Full-reception quantity & Kodak-24 result \\
\midrule
Mean PSNR, stock TCM & $38.0445$\,dB \\
Mean PSNR, PASG & $38.0466$\,dB \\
Mean paired PSNR difference & $+0.0020$\,dB \\
Maximum absolute PSNR difference & $0.0139$\,dB \\
Minimum inter-reconstruction PSNR & $42.58$\,dB \\
PASG-schedule endpoint PSNR spread & $0.0007$\,dB \\
PASG-schedule endpoint rate spread & $0.0002$\,bpp \\
\bottomrule
\end{tabular}
\caption{Full-reception endpoint comparison on Kodak-24 with the frozen TCM backbone at $\lambda=0.05$. The direct comparison uses the main ROI-first 15-group PASG schedule and monolithic stock TCM. The last two rows report a separate five-source PASG schedule-invariance experiment.}
\label{tab:full-reception}
\end{table}

\paragraph{Packetization, header, and runtime overhead.}
We compare the 15 independently flushed PASG group streams with a monolithic entropy stream for the same frozen TCM operating point on Kodak-24 ($\lambda{=}0.05$). Both totals include the identical hyperprior. The PASG total additionally includes the $35$-byte priority stream, while the entropy-stream difference ($299$\,B/image, $\approx 20$\,B/group) jointly reflects group-specific replay contexts and independent rANS termination. The reported percentage ($0.88\%$) is the mean of per-image excess ratios relative to the monolithic stream ($0.78\%$ when pooled over all 24 images), isolating grouping and priority-side-information overhead rather than physical-frame headers, the $711$-byte JSON metadata header, feedback, or retransmissions. Table~\ref{tab:packetization-overhead} reports the dataset mean and per-image range. The mean aggregate excess is $334$ bytes per image ($35$\,B map $+$ $299$\,B entropy excess, or $\approx 22$\,B/group including the map).

Counting one copy of every data frame in the sender manifests (metadata header, priority map, hyperprior, and 15 region streams; excluding retransmissions and feedback), physical framing adds a $10$-byte header per $232$-byte frame: at $\lambda{=}0.05$, this totals $2{,}070$\,B/image across $207.0$ frames ($4.50\%$ pooled of $45{,}975$\,B transmitted bytes; $0.935$\,bpp with frame headers and $0.893$\,bpp payload); at the hardware LoRa operating point ($\lambda{=}0.0025$), it totals $494$\,B/image across $49.4$ frames ($5.30\%$ pooled of $9{,}310$\,B transmitted bytes). On an idle NVIDIA A100-SXM4-80GB GPU (CUDA-synchronized, $2$ warm-up images, $\lambda{=}0.05$), PASG encoding takes $0.30$\,s/image ($0.296$\,s) plus $0.04$\,s ($0.041$\,s) for MDSAM inference versus $0.14$\,s ($0.138$\,s) for native TCM, and full decoding takes $0.32$\,s ($0.316$\,s) versus $0.15$\,s ($0.153$\,s) for native TCM (summarized in main-text Table~\ref{tab:overhead}).

\begin{table}[!htbp]
\centering
\small
\setlength{\tabcolsep}{3pt}
\begin{tabular}{@{}lr@{}}
\toprule
Packetization quantity & Measured value \\
\midrule
Mean overhead (per-image mean) & $0.88\%$ \\
Mean rate increase & $+0.0068$\,bpp \\
Per-image overhead range & $0.41$--$1.70\%$ \\
Mean excess / image & $334$\,B ($35$\,B map $+$ $299$\,B) \\
Entropy excess / $15$ groups & $\approx 20$\,B/grp ($\approx 22$\,B w/ map) \\
\bottomrule
\end{tabular}
\caption{Measured overhead of grouped PASG coding and the $35$-byte priority stream relative to one monolithic stream (Kodak-24, $\lambda=0.05$). Physical-frame headers ($2{,}070$\,B across $207$ frames, $4.50\%$ pooled), the $711$-B metadata header, and retransmission overheads are excluded here and accounted for separately in transport evaluations.}
\label{tab:packetization-overhead}
\end{table}

\paragraph{Deterministic completion rules and boundary continuity.}

This experiment evaluates the image-space effect of deterministic completion without changing the entropy-decoding validity of received groups. It runs on the deployed region-major schedule of the main text, truncated at three prefixes of $\Pi$: the first data group (slice $0$ of the high-saliency region), the complete high-saliency region, and the complete high- and mid-saliency regions. On Kodak-24 with frozen TCM, we decode each prefix and complete all remaining latent positions using zero, global-mean, neighbor, or quantized conditional-mean filling before synthesis. The conditional-mean case is bit-identical to the deployed receiver. Main-text Table~\ref{tab:fill} reports the resulting full-image PSNR across all 24 images at every prefix (full-latent oracle: $38.01$\,dB). Quantized conditional-mean filling is best at every prefix, outperforming neighbor filling, the strongest alternative, by $5.16$, $7.54$, and $7.39$\,dB at the three prefixes, with a positive paired margin on every image. The alternatives need not improve as the prefix grows (global-mean filling drops from $16.53$ to $14.86$\,dB between the first two prefixes) because their filled values are inconsistent with the decoded content.

At intermediate prefixes, the entire image is reconstructed with spatially varying fidelity: delivered high-priority regions are progressively refined while undelivered regions remain coarser. Because received and estimated latents are jointly processed by the same synthesis transform, transitions across region boundaries are substantially smoother than hard pixel-space stitching. Table~\ref{tab:seam-ratio} quantifies boundary discontinuities using the \emph{seam ratio} (boundary error jump relative to nearby interior jumps, where $1.00$ indicates no excess discontinuity).

\begin{table}[!htbp]
\centering
\small
\setlength{\tabcolsep}{4pt}
\begin{tabular}{@{}lcccc@{}}
\toprule
Method & $25\%$ & $50\%$ & $75\%$ & Full \\
\midrule
Hard pixel stitching & $1.73$ & $1.34$ & $1.13$ & -- \\
\textbf{PASG} & $\mathbf{1.22}$ & $\mathbf{1.12}$ & $\mathbf{1.05}$ & $\mathbf{1.00}$ \\
\bottomrule
\end{tabular}
\caption{Boundary discontinuity measured by seam ratio ($1.00 =$ no excess discontinuity) across partial and full reception on Kodak-24.}
\label{tab:seam-ratio}
\end{table}

\subsection{Scheduling, Grouping, and Control Ablations}
\label{sec:s5}

\paragraph{True-context re-encoded uniform control.}
In our primary same-backbone control, PASG and TCM uniform share the exact same $15$ encoded groups, replay contexts, entropy tables, and payloads so that scheduling order is isolated strictly. To test sensitivity to re-encoding under native contexts, we additionally re-encode slice-first uniform delivery using true autoregressive contexts without mean-filled replay. Although true-context re-encoding reduces bitrate by $0.43$--$0.54\%$, Table~\ref{tab:reencoded-uniform} shows that PASG still retains large hi-ROI BD-PSNR gains across all three datasets.

\begin{table}[!htbp]
\centering
\small
\setlength{\tabcolsep}{4pt}
\begin{tabular}{@{}lccc@{}}
\toprule
Dataset & Kodak & DIV2K & CLIC \\
\midrule
PASG hi-ROI BD-PSNR (dB) & $+5.80$ & $+5.47$ & $+5.12$ \\
\bottomrule
\end{tabular}
\caption{PASG hi-ROI BD-PSNR gains over slice-first uniform delivery re-encoded with true autoregressive contexts (without mean-filled replay, $0.43$--$0.54\%$ lower bitrate).}
\label{tab:reencoded-uniform}
\end{table}

\paragraph{Group-count and saliency tile-size sensitivity.}
With TCM's fixed $S{=}5$ slices, we vary the number of saliency tiers ($\text{groups}=\text{tiers}\times 5$) and tile size $\tau$. Table~\ref{tab:group-tau-ablation} shows that finer grouping does not necessarily improve ROI quality due to context and framing trade-offs, and that $15$ groups ($3$ tiers) with $\tau{=}4$ provides the best balance among the tested configurations.

\begin{table}[!htbp]
\centering
\small
\setlength{\tabcolsep}{4pt}
\begin{tabular}{@{}llcc@{}}
\toprule
\multicolumn{4}{@{}l}{\emph{(a) Group count ablation on Kodak-24 (PSNR, dB)}} \\
Groups & Configuration & Hi@$0.15$ & Mid@$0.30$ \\
\midrule
10 & Merge mid/low & $31.64$ & $25.09$ \\
\textbf{15} & \textbf{Default (3 tiers)} & $\mathbf{31.64}$ & $\mathbf{27.87}$ \\
20 & Split high & $29.93$ & $27.80$ \\
\midrule
\multicolumn{4}{@{}l}{\emph{(b) Saliency tile-size ablation (hi-ROI BD-PSNR gain, dB)}} \\
Tile size & $\tau=2$ & $\tau=4$ (default) & $\tau=8$ \\
\midrule
Gain (dB) & $+5.05$ & $\mathbf{+7.06}$ & $+4.65$ \\
\bottomrule
\end{tabular}
\caption{Sensitivity to saliency grouping granularity and tile quantization $\tau$ on Kodak-24 ($\lambda=0.05$).}
\label{tab:group-tau-ablation}
\end{table}

\paragraph{Scheduling-order ablation.}
Table~\ref{tab:supp-scheduling} isolates scheduling order while holding the codec, replay, framing, completion, and evaluation masks fixed. We compare a random valid order, the original TCM slice-major order, a greedy oracle that sends the group with the largest ground-truth gain per byte first, the main-text \emph{Tier} baseline (PASG's high-to-low region priorities, but each region delivered as a single monolithic $S$-slice stage), and the proposed dependency-respecting high-to-low saliency order. PASG achieves the highest early hi-ROI quality, outperforming the slice-major order by $5.64$\,dB and the greedy oracle by $2.36$\,dB. Tier's nominally higher entry is a coverage artifact of its coarse three-point curve: the value averages only the $20$ of $24$ images whose complete high-region stage costs at most $0.30$\,bpp, and on those $20$ images PASG reaches $37.25$\,dB and is higher on every image. Tier also has the lowest progressive g-nAUC among the saliency-guided schedules and a certified context-valid byte ratio of $0.20$ (versus $1.00$ for PASG), so slice-level granularity costs nothing at matched bpp in the clean channel. The erasure comparison below shows what it buys. The lower g-nAUC of the saliency-guided schedules is consistent with their intended trade-off: they allocate early rate to salient regions rather than maximizing uniform full-image refinement.

\begin{table}[!htbp]
\centering
\small
\setlength{\tabcolsep}{5pt}
\begin{tabular}{@{}lrr@{}}
\toprule
Scheduling order & hi-ROI@.30$\uparrow$ & g-nAUC$\uparrow$ \\
\midrule
Random & $26.38$ & $30.00$ \\
Slice-major (TCM uniform) & $30.63$ & $\mathbf{30.86}$ \\
Greedy $\Delta U$/byte$^{\dagger}$ & $33.91$ & $29.46$ \\
Tier (monolithic stages)$^{\ddagger}$ & $37.16$ & $28.19$ \\
\textbf{PASG} & $\mathbf{36.27}$ & $28.56$ \\
\bottomrule
\end{tabular}
\caption{Scheduling-order ablation on Kodak-24. hi-ROI@.30 is hi-ROI PSNR at $0.30$\,bpp. g-nAUC is the global normalized area under the progressive PSNR curve, computed as the mean full-image progressive PSNR over $[0.25,0.77]$\,bpp. $^{\dagger}$Myopic oracle using ground-truth utility gains. $^{\ddagger}$Averaged over the $20$ of $24$ images whose complete high-region stage costs at most $0.30$\,bpp (Tier's three-point curve is undefined below its first stage on the rest). On the same $20$ images PASG reaches $37.25$\,dB and is higher on every image. Table~\ref{tab:supp-tier-erasure} reports Tier under erasures.}
\label{tab:supp-scheduling}
\end{table}

\paragraph{Tier granularity under erasures.}
\label{sec:s5-tier}
Tier uses the same transmitted traces, groups, protection, retransmissions, and airtime as PASG. Only the decoding unit changes: Tier certifies a region after all $S$ slices arrive, while PASG certifies each complete slice prefix.

Table~\ref{tab:supp-tier-erasure} shows a 3.0--3.2\,dB hi-ROI gap at $1.0R_0$ and later $T_{28}$ for Tier. The four paired PASG--Tier effects are $+3.05$ to $+3.18$\,dB. Their image-clustered bootstrap 95\% intervals exclude zero. This result isolates the value of slice-level granularity under erasures.

\begin{table}[!htbp]
\centering
\small
\setlength{\tabcolsep}{2.5pt}
\begin{tabular}{@{}lrrrrrr@{}}
\toprule
 & \multicolumn{3}{c}{PER 0.15} & \multicolumn{3}{c}{GE severe} \\
\cmidrule(lr){2-4}\cmidrule(lr){5-7}
Schedule & $T_{28}\!\downarrow$ & $Q_{\rm gray}^{\rm ROI}\!\uparrow$ & $Q_{\rm gray}^{\rm full}\!\uparrow$ & $T_{28}\!\downarrow$ & $Q_{\rm gray}^{\rm ROI}\!\uparrow$ & $Q_{\rm gray}^{\rm full}\!\uparrow$ \\
\midrule
\multicolumn{7}{@{}l}{\emph{Medium protection profile}} \\
Uniform (TCM) & 1.3 & $22.84$ & $20.09$ & 1.3 & $22.95$ & $20.41$ \\
Tier & $\mathbf{0.7}$ & $29.69$ & $21.89$ & 1.0 & $28.49$ & $21.57$ \\
\textbf{PASG} & $\mathbf{0.7}$ & $\mathbf{32.87}$ & $\mathbf{25.48}$ & $\mathbf{0.7}$ & $\mathbf{31.57}$ & $\mathbf{24.71}$ \\
\midrule
\multicolumn{7}{@{}l}{\emph{Bad protection profile}} \\
Uniform (TCM) & 1.3 & $23.25$ & $20.45$ & 1.3 & $23.61$ & $20.87$ \\
Tier & 0.7 & $31.80$ & $22.64$ & 0.7 & $31.24$ & $22.55$ \\
\textbf{PASG} & $\mathbf{0.5}$ & $\mathbf{34.97}$ & $\mathbf{26.68}$ & $\mathbf{0.5}$ & $\mathbf{34.28}$ & $\mathbf{26.17}$ \\
\bottomrule
\end{tabular}
\caption{Tier granularity under erasures on Kodak-24. $Q_{\rm gray}$ is reported at $1.0R_0$ over 100 trials per image and channel.}
\label{tab:supp-tier-erasure}
\end{table}

\subsection{Saliency Transfer and Independent Evaluation}
\label{sec:s6}
\paragraph{DeepGaze IIE evaluation.}
\label{sec:s6-transfer}
DeepGaze IIE defines both the scheduling regions and hi-ROI metric. The transport protocol remains unchanged. Table~\ref{tab:erasure-deepgaze} reports failure-aware $Q_{\rm gray}$ over all trials, whereas the main-text DeepGaze row (Table~\ref{tab:deepgaze}) reports success-conditioned $Q_{\rm succ}$ over successfully decoded trials only.

\begin{table}[!htbp]
\centering
\small
\setlength{\tabcolsep}{1.6pt}
\begin{tabular}{@{}lrrrrrr@{}}
\toprule
 & \multicolumn{3}{c}{PER 0.15} & \multicolumn{3}{c}{GE severe} \\
\cmidrule(lr){2-4}\cmidrule(lr){5-7}
Method & $T_{28}\!\downarrow$ & $Q_{\rm gray}^{\rm ROI}\!\uparrow$ & $Q_{\rm gray}^{\rm full}\!\uparrow$ & $T_{28}\!\downarrow$ & $Q_{\rm gray}^{\rm ROI}\!\uparrow$ & $Q_{\rm gray}^{\rm full}\!\uparrow$ \\
\midrule
\multicolumn{7}{@{}l}{\emph{Good protection profile}} \\
Uniform (TCM) & $>$1.3 & $19.88$ & $21.93$ & $>$1.3 & $20.17$ & $22.00$ \\
DPICT & $>$1.3 & $15.21$ & $16.45$ & $>$1.3 & $15.85$ & $17.15$ \\
CTC & $>$1.3 & $14.34$ & $14.72$ & $>$1.3 & $15.51$ & $16.04$ \\
VaM-PIC$^{\dagger}$ & $>$1.3 & $12.80$ & $13.01$ & $>$1.3 & $13.25$ & $13.50$ \\
\textbf{PASG} & $>$1.3 & $19.89$ & $21.95$ & $>$1.3 & $20.18$ & $22.00$ \\
\midrule
\multicolumn{7}{@{}l}{\emph{Medium protection profile}} \\
Uniform (TCM) & 1.0 & $30.74$ & $27.78$ & 1.0 & $29.86$ & $27.15$ \\
DPICT & $>$1.3 & $27.69$ & $28.98$ & $>$1.3 & $26.83$ & $28.17$ \\
CTC & 0.7 & $29.18$ & $\mathbf{30.33}$ & 1.0 & $28.57$ & $\mathbf{29.71}$ \\
VaM-PIC$^{\dagger}$ & 0.7 & $29.05$ & $29.98$ & $>$1.3 & $27.86$ & $28.75$ \\
\textbf{PASG} & $\mathbf{0.5}$ & $\mathbf{34.19}$ & $26.65$ & $\mathbf{0.5}$ & $\mathbf{33.10}$ & $26.09$ \\
\midrule
\multicolumn{7}{@{}l}{\emph{Bad protection profile}} \\
Uniform (TCM) & 1.0 & $32.15$ & $28.80$ & 1.0 & $31.65$ & $28.55$ \\
DPICT & 0.7 & $29.19$ & $30.41$ & 0.7 & $28.76$ & $30.02$ \\
CTC & 0.7 & $30.18$ & $31.35$ & 0.7 & $29.94$ & $31.11$ \\
VaM-PIC$^{\dagger}$ & 0.7 & $31.16$ & $\mathbf{32.15}$ & 0.7 & $30.65$ & $\mathbf{31.63}$ \\
\textbf{PASG} & $\mathbf{0.5}$ & $\mathbf{36.32}$ & $27.65$ & $\mathbf{0.5}$ & $\mathbf{35.89}$ & $27.30$ \\
\bottomrule
\end{tabular}
\caption{Cross-codec erasure results when DeepGaze IIE defines the saliency regions used for scheduling and hi-ROI evaluation (Kodak-24, matched airtime). The hi-ROI and full-image columns report failure-aware $Q_{\rm gray}$ at $1.0R_0$, with every failed trial assigned the same per-image flat-gray reconstruction. PASG reaches $T_{28}=0.5R_0$ under the medium and bad protection profiles on both channels. $^{\dagger}$VaM-PIC is an oracle upper bound.}
\label{tab:erasure-deepgaze}
\end{table}

\paragraph{Independent semantic evaluation.}
\label{sec:s6-independent}
MDSAM drives scheduling, but neither human-annotated COCO object boxes nor Faster R-CNN detections are used by the scheduler. The COCO-500 experiment uses 500 \texttt{val2017} images (3542 object boxes) and a frozen Faster R-CNN R50-FPN v2. Erasure AP uses 100 trials per image and channel, following the channel and airtime-matching protocol defined earlier (the ``Channel Model, Packet Traces, and Airtime Matching'' subsection). Failed trials contribute zero detections, and trials are aggregated within image before averaging images; the resulting detection AP is reported in main-text Table~\ref{tab:coco-fairness}(b).

\subsection{Hardware Evaluation}
\label{sec:s7}
\begin{figure}[!htbp]
\centering
\includegraphics[width=0.9\linewidth]{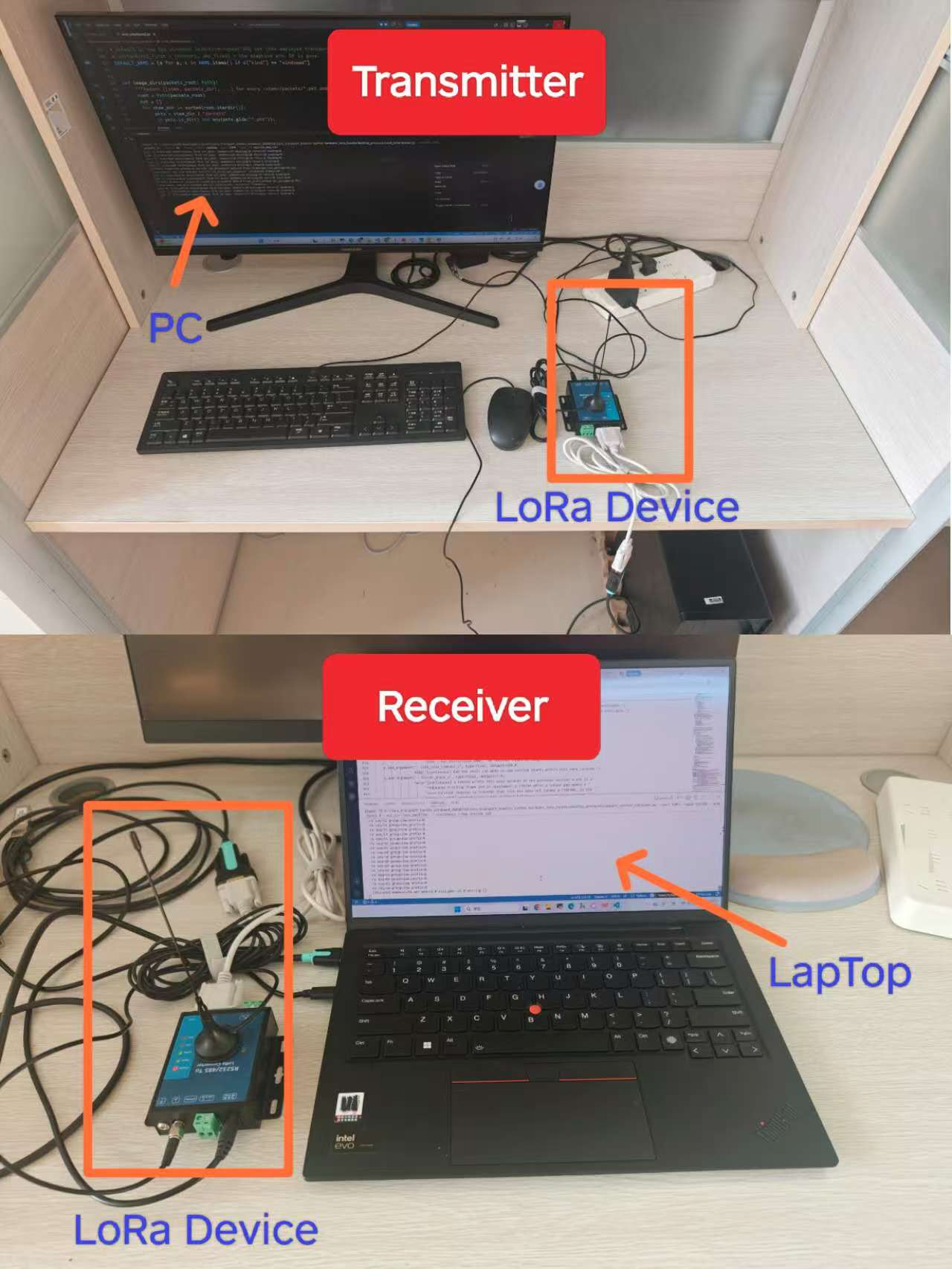}
\caption{LoRa testbed. Top: the transmitter host PC drives a USR-LG206-L-H20 terminal over a serial link. Bottom: the receiver laptop logs frames from a second terminal and runs the certified-prefix receiver.}
\label{fig:hw-testbed}
\end{figure}

The testbed uses USR-LG206-L-H20 terminals, Semtech SX1268 transceivers, and frozen TCM at $\lambda=0.0025$. Figure~\ref{fig:hw-testbed} shows the two ends of the physical link. Table~\ref{tab:lora_config} reports the radio configuration. Each 232-byte frame is transmitted without additional fragmentation. Logs record every frame, retransmission, timestamp, SNR/RSSI sample, and CRC outcome. Reconstruction uses the receiver described in the main text. In the principal campaign, ROI-first with windowed UEP exceeds uniform delivery with the same protection by $+2.72$\,dB at 50\% airtime (paired image-level 95\% bootstrap CI $[+1.99,+3.40]$, $n=24$).

\begin{table}[!htbp]
\centering
\small
\begin{tabular}{ll}
\toprule
\textbf{Parameter} & \textbf{Specification} \\
\midrule
Hardware terminal & USR-LG206-L-H20 \\
LoRa transceiver & Semtech SX1268 \\
Host interface & Serial (RS232/RS485) \\
Carrier frequency & 470\,MHz \\
Spreading factor (SF) & 8 \\
Bandwidth (BW) & 125\,kHz \\
Coding rate (CR) & 4/5 \\
Transmit power & 20\,dBm (maximum) \\
Receive sensitivity & $-148$\,dBm \\
LoRa frame size & 232 bytes ($222+10$) \\
\bottomrule
\end{tabular}
\caption{LoRa testbed configuration.}
\label{tab:lora_config}
\end{table}

\begin{table}[!htbp]
\centering
\small
\setlength{\tabcolsep}{3pt}
\begin{tabular}{@{}lcccccc@{}}
\toprule
& \multicolumn{2}{c}{A: $+7.0$\,dB} & \multicolumn{2}{c}{B: $+13.7$\,dB} & \multicolumn{2}{c}{C: $-6.5$\,dB} \\
\cmidrule(lr){2-3}\cmidrule(lr){4-5}\cmidrule(lr){6-7}
Policy & $50\%$ & Final & $50\%$ & Final & $50\%$ & Final \\
\midrule
Uniform               & 25.19 & 27.60 & 25.19 & 27.52 & 25.70 & 26.38 \\
\;+ windowed UEP      & 25.17 & 29.08 & 25.30 & 28.75 & 25.76 & 27.78 \\
ROI-first             & 28.10 & 28.17 & 27.50 & 27.29 & 29.03 & 28.72 \\
\;+ windowed UEP      & 28.20 & 28.72 & 28.14 & 29.14 & 28.52 & 28.89 \\
\;+ adaptive UEP      & 28.20 & 28.86 & 28.41 & 29.14 & 29.08 & 28.82 \\
\bottomrule
\end{tabular}
\caption{Additional LoRa campaigns. Values are hi-ROI PSNR at $50\%$ of each session's own airtime and at the end of the session. Runs A/B use the same protocol and image set under different link conditions. Run C is a severe-link stress test whose policies do not share a matched airtime budget, so its $50\%$ column marks different absolute times per policy.}
\label{tab:hw-weak0725}
\end{table}

The principal campaign reported in the main text interleaves Kodak-24 and five policies over one weak link (mean SNR $3.5$\,dB; RSSI $-103$\,dBm). Table~\ref{tab:hw-weak0725} reports separate additional campaigns. Runs A/B use the same protocol and image set over two stronger links (mean SNR $+7.0$ and $+13.7$\,dB; mean RSSI $-94.3$ and $-95.4$\,dBm, respectively; $120$ sessions each). Averaged across these two runs, unprotected ROI-first exceeds unprotected uniform delivery by $+2.61$\,dB at half airtime and $+0.17$\,dB at the end of the transmission session. Run C uses a much weaker link (mean SNR $-6.5$\,dB; mean RSSI $-116.2$\,dBm). Unlike the principal campaign and Runs A/B, its policies do not share a matched airtime budget: protected transmissions ran for $97$--$129$\,s versus $40$\,s without protection. The Run C columns therefore report success-conditioned performance under a severe link and unequal airtime budgets. Because received sessions carry no policy label, we recover policy attribution from the send- and receive-side logs. We retain the same 14 medium-confidence images for all five policies. The remaining images are excluded because of low attribution confidence or session fragmentation caused by \texttt{frame\_timeout}. Within this common subset, the uniform, ROI-first, and adaptive-UEP arms decode all 14 sessions. Each fixed-UEP arm decodes 13 of 14 sessions, giving a valid rate of $0.93$.

\subsection{Additional Qualitative Results}
\label{sec:s8}
\paragraph{Cross-backbone examples.}
\begin{figure*}[t]
\centering
\includegraphics[width=\textwidth]{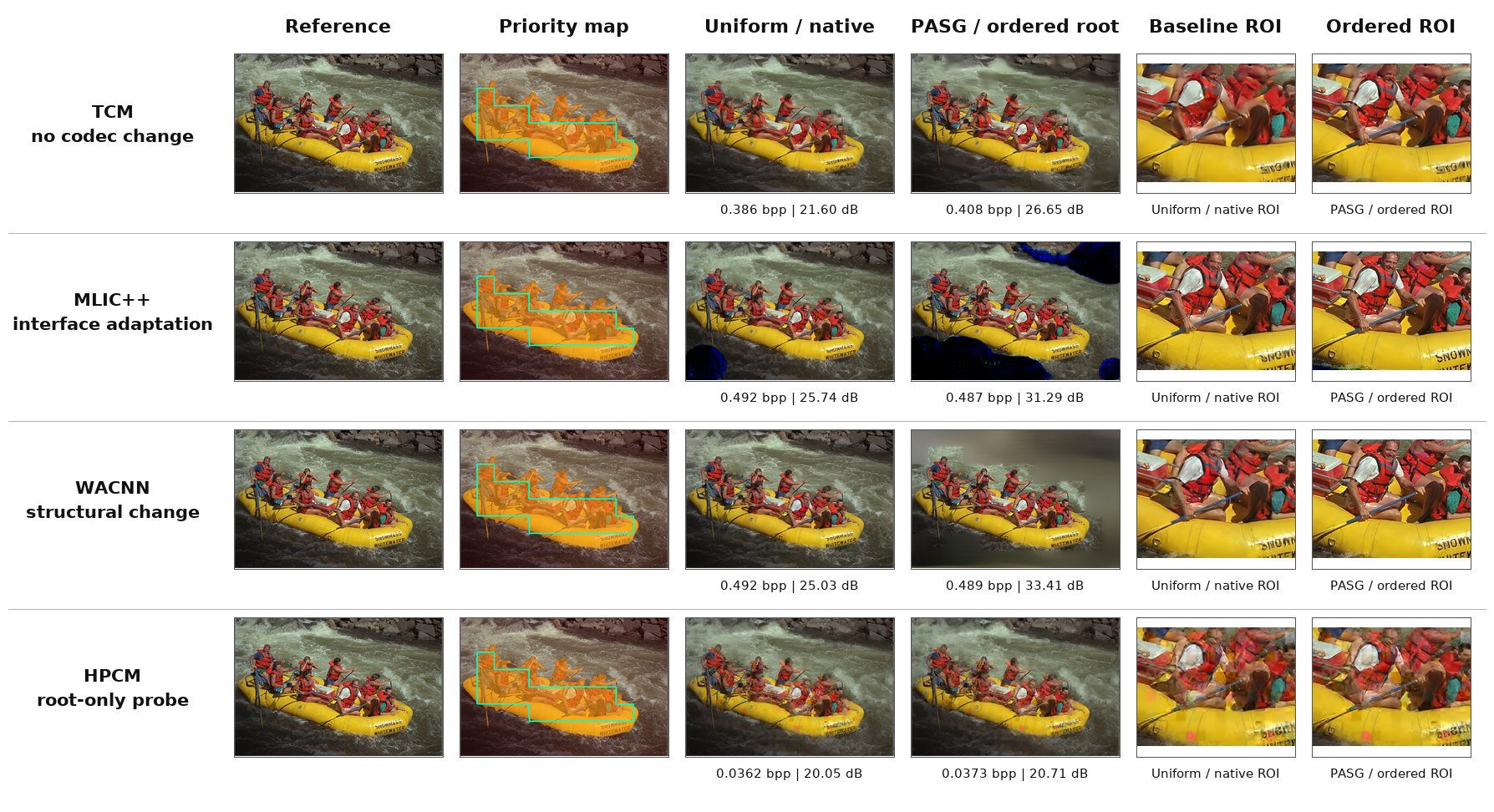}
\caption{Cross-backbone qualitative examples on \texttt{kodim14}. The orange fill and cyan boundary denote the same image-space MDSAM high-priority region in every row. TCM, MLIC++, and WACNN compare uniform delivery with PASG. HPCM compares its native root order with the saliency-ordered root-only probe. The printed values are actual rate and hi-ROI PSNR. HPCM uses likelihood-based rate estimates including the 35-byte priority map.}
\label{fig:cross-backbone-qualitative}
\end{figure*}
Figure~\ref{fig:cross-backbone-qualitative} uses the same Kodak image, MDSAM map, high-priority overlay, and ROI crop for all four backbones. TCM, MLIC++, and WACNN use the nearest available real causal stage boundaries in actual rate, without interpolation. HPCM remains a near-matched root-only probe rather than a full PASG integration. The visible dark or colored smearing in the MLIC++ PASG example occurs mainly in low-priority regions whose latent groups are not yet available at this causal prefix. It results from deterministic completion propagated through the MLIC++ synthesis transform, rather than an entropy-decoding error in the received replay-valid groups. Each pair is therefore interpreted within its own row, not across codecs.

\paragraph{Matched-airtime erasure example.}
\begin{figure*}[t]
\centering
\includegraphics[width=\textwidth]{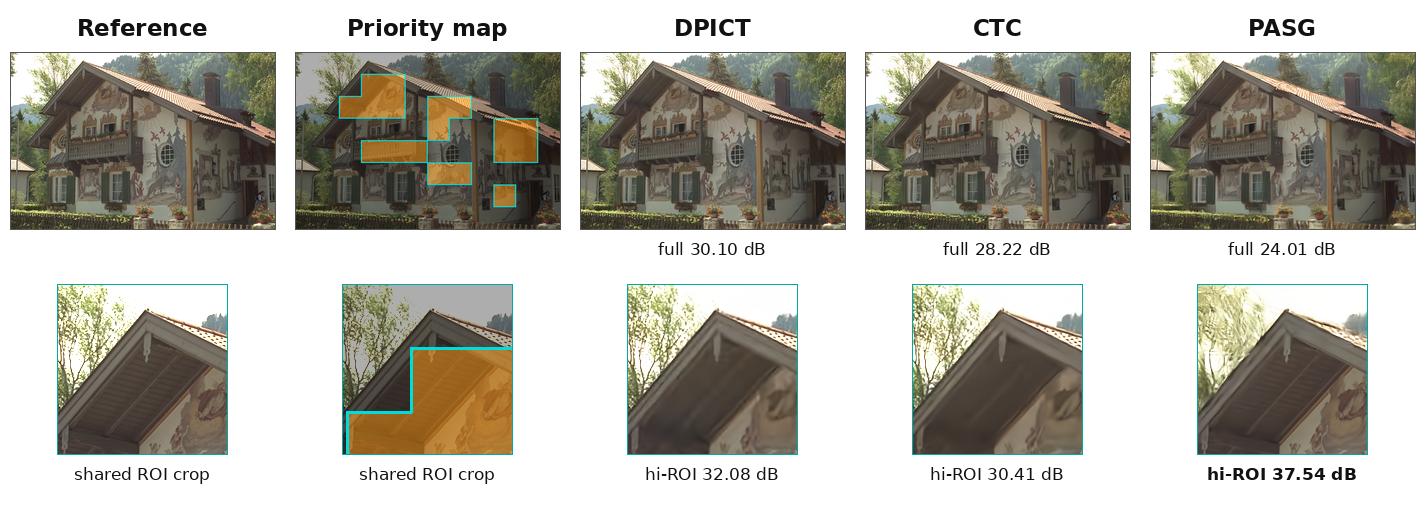}
\caption{Cross-codec reconstruction under identical transport conditions: \texttt{kodim24}, GE severe, medium protection profile, budget $1.0R_0$ ($170.228$\,s), and shared trial-0 trace (CRC32 $2859370473$). All methods are scored with the same priority map and ROI crop. DPICT and CTC do not use this map for scheduling. Full-image and hi-ROI PSNR are reported below each reconstruction.}
\label{fig:fixed-trace-qualitative}
\end{figure*}

Figure~\ref{fig:fixed-trace-qualitative} fixes the image, airtime, channel, protection profile, and packet-erasure trace. We use the first pre-generated erasure trial, shared by all methods, rather than selecting a separate representative result for each method. DPICT and CTC show the highest embedded level recoverable from the received packets, whereas PASG decodes the delivered replay-valid groups and mean-fills the remaining positions.

\end{document}